\documentclass[10pt,twocolumn,letterpaper]{article}
\usepackage{cvpr}
\usepackage{algorithm,algpseudocode,fvextra,tabularx}
\definecolor{cvprblue}{rgb}{0.21,0.49,0.74}
\usepackage[breaklinks,colorlinks,allcolors=cvprblue]{hyperref}
\hypersetup{pdftitle={ReSight: Agentic Tracking for Referring Video Object Segmentation}}
\title{ReSight: Agentic Tracking for Referring Video Object Segmentation}
\hypersetup{pdfauthor={Ardalan Aryashad, Parsa Razmara, Tina Khezresmaeilzadeh, Sajjad Ghiasvand, Seyedarmin Azizi}}
\author{Ardalan Aryashad$^{1,*}$\quad Parsa Razmara$^{1,*}$\quad Tina Khezresmaeilzadeh$^{1}$\\[2pt]
Sajjad Ghiasvand$^{2}$\quad Seyedarmin Azizi$^{1}$\\[4pt]
{\normalsize $^{1}$University of Southern California, USA\qquad $^{2}$UC Santa Barbara, USA}\\[2pt]
{\small $^{*}$Equal contribution}}

\date{}
\begin{document}
\maketitle

\begin{abstract}
Referring video object segmentation aims to segment and follow the object described by a sentence throughout a video.
A tracker must preserve the target's identity through motion, disappearance, and interactions with similar objects, since a mistaken association can persist across many frames.
We present a training-free agentic framework that equips a multimodal large language model with tools to look, track, and reconsider.
The agent combines visual inspection, point-based mask editing, track propagation, and editable written memory to follow the original referring expression.
Current predictions and a short visual history inform its decisions, while its notes record observations, uncertainty, and plans for subsequent checks.
It can review a corrected mask, reconsider its target choice, mark the target as absent, and choose when to inspect again.
The tracker produces a mask for every frame between inspections.
During inference, the agent uses only current and past observations, receives no annotations, and cannot revise predictions already emitted.
Unlike approaches that select evidence from the complete video before answering, our framework allows the agent to reconsider its track as the video unfolds.
We evaluate the framework on ReasonVOS, MeViS, and Long-RVOS.
The framework achieves \textbf{79.6\%} J\&F on ReasonVOS, \textbf{88.1\%} on MeViS, and \textbf{77.1\%} on Long-RVOS.
In a controlled study on a set of ReasonVOS videos with Qwen3-VL-8B, later decisions yield an absolute J\&F gain of \textbf{7.5 percentage points} over propagating the same initial selection without further intervention.
This result highlights the value of revisiting target identity and acting on new visual evidence throughout a video.
\end{abstract}

\section{Introduction}
\label{sec:introduction}
Given a video and a natural language description, referring video object segmentation (RVOS) determines which pixels belong to the described target in each frame. For example, a user might ask for ``the dog that chases the ball'' in a video of several dogs playing together. Resolving this request requires observing how the dogs move and interact with the ball over time. The system must then keep track of the same dog when it passes behind another dog, leaves the frame, or reappears among similar animals. If the tracker starts following the wrong dog, it may continue doing so for many frames, making recovery difficult in longer videos. These challenges motivate benchmarks such as MeViS, which emphasizes motion-dependent descriptions, and Long-RVOS, which includes longer sequences with disappearance and reappearance~\cite{ding2023mevis,liang2026longrvos}.

Promptable video models provide a useful starting point for this task. SAM~2 accepts spatial prompts and propagates masks using a learned visual memory~\cite{ravi2024sam2}. OnlineRefer and SAMWISE introduce language-aware temporal mechanisms for following a referred object~\cite{wu2023onlinerefer,cuttano2025samwise}. Even with these capabilities, a plausible mask can surround the wrong individual, so the system needs to check whether its track still matches the original description. Agentic approaches bring language reasoning into this process: Refer-Agent uses frame selection, grounding, and reflection, while AgentRVOS reasons over candidate object tracks~\cite{jiang2026referagent,jin2026agentrvos}. Both use observations drawn from the complete video to resolve the request. The online variant of CoT-RVS checks incoming frames at a fixed interval; its keyframe selector receives the current image and query, without the predicted mask or written notes from earlier checks~\cite{kao2026cotrvs}. Since a tracker following a look-alike can still produce a convincing mask, recognizing an identity error requires comparing the prediction with the original request and acting on new evidence. This motivates a supervisor that examines its predicted masks, revisits its target choice, and chooses when to inspect again from the available observations.

We present a training-free framework in which a multimodal language model uses visual tools and written memory to look, track, and reconsider throughout a video. The motivation is to let the system revisit its decisions when new observations challenge its earlier understanding of the target. The agent relates the current scene to the original request and previous observations, assesses whether the track still follows the intended object, and decides when another inspection would be useful. Tracking continues between these checks, while the agent can intervene when the evidence calls for a different choice.

We evaluate the framework on ReasonVOS~\cite{bai2024videolisa}, MeViS, and  Long-RVOS. These datasets provide a range of language descriptions, object interactions, and video lengths for examining segmentation quality and consistency over time. We also examine the agent's decisions and written memory to understand how it responds to changes in target appearance and visibility. Our main contributions are:
\begin{itemize}
    \item \textbf{An agentic framework for RVOS.} We combine visual tools, tracking, and editable written memory in a sequential process without task-specific training.
    \item \textbf{Adaptive inspection and reconsideration.} The agent chooses when to inspect its predictions and can revise its target choices as new evidence becomes available.
    \item \textbf{Evaluation and controlled analysis.} We evaluate the framework on ReasonVOS, MeViS, Long-RVOS,  and show that later actions improve J\&F.
\end{itemize}

\section{Related Work}
\label{sec:related-work}

\subsection{Referring Video Segmentation}
Learning a shared representation of language and video has been a central direction in RVOS. MTTR treats video and text jointly as a sequence prediction problem, while ReferFormer uses language-conditioned object queries to link predictions across frames~\cite{botach2022mttr,wu2022referformer}. Reasoning segmentation broadens the language interface beyond direct descriptions of appearance. LISA introduces image segmentation from implicit requests, while VideoLISA and VISA extend language-guided reasoning segmentation to video~\cite{lai2024lisa,bai2024videolisa,yan2024visa}.
Benchmark design has developed alongside these models. MeViS emphasizes descriptions that depend on motion~\cite{ding2023mevis}, while ReasonVOS and ReVOS introduce requests that require interpreting video context and indirect instructions~\cite{bai2024videolisa,yan2024visa}. Long-RVOS adds longer sequences, disappearance, and reappearance~\cite{liang2026longrvos}. These settings make the connection between a description and an individual harder to maintain in the video. Our framework focuses on giving an agent a way to revisit that connection during tracking, using its observations and memory.

\subsection{Online and Promptable Tracking}
Online processing places particular importance on what the system can retain from earlier frames. OnlineRefer propagates query information to guide current segmentation~\cite{wu2023onlinerefer}, and SAMWISE introduces learned language and temporal adapters for streaming-style referring segmentation~\cite{cuttano2025samwise}. SAM~2 provides a promptable tracker that accepts spatial inputs and propagates masks through streaming visual memory~\cite{ravi2024sam2}. These approaches support predictions as frames arrive, but the tracked object can still become inconsistent with the referring expression.
The organization of visual memory also affects how errors persist. XMem combines memory stores operating at different timescales, while Cutie uses object-level memory reading to reduce distracting pixel matches~\cite{cheng2022xmem,cheng2024cutie}. SAM2Long maintains several segmentation pathways and selects the final pathway after processing the video~\cite{ding2025sam2long}. These methods improve how visual evidence is stored or retrieved. We complement this visual memory with editable language notes and agent-selected inspections, so the system can reconsider what it is following and when another check is needed.

\subsection{Multimodal Reasoning and Agents}
Agentic methods add decisions about which evidence to inspect and how to act on it. Refer-Agent combines frame selection, grounding, and reflection over intermediate predictions~\cite{jiang2026referagent}. AgentRVOS generates candidate tracks with SAM~3 and narrows their spatial and temporal scope through multimodal reasoning~\cite{jin2026agentrvos,carion2025sam3}. VideoSEG-O3 learns a multi-turn policy for requesting temporal and spatial evidence~\cite{dai2026videosego3}, while TCoVP organizes reasoning around timestamped object references and spatial evidence~\cite{wen2026tcovp}. ReflexTrack explicitly reviews predicted masks and repairs unreliable intervals after inspecting the video-level mask sequence~\cite{li2026reflextrack}. These works establish visual evidence selection and reflection as important parts of RVOS, with several methods using context sampled across the full video.
Sequential tracking raises an additional problem: deciding when to inspect again using the observations available so far. CoT-RVS offers a close online predecessor, periodically asking a multimodal model whether a frame should update the tracked mask~\cite{kao2026cotrvs}. Our agent chooses its next inspection, maintains editable notes across checks, and can review the effect of a correction. This brings evidence collection, memory, and reconsideration into the ongoing tracking process. Table~\ref{tab:prior} summarizes these architectural distinctions and the features described for each configuration.

\begin{table}[t]
\centering
\small
\newcommand{\rwyes}{\ensuremath{\checkmark}}
\newcommand{\rwno}{\ensuremath{\times}}
\setlength{\tabcolsep}{3.5pt}
\renewcommand{\arraystretch}{1.18}
\caption{Architectural comparison of methods. TF: training free; C: using only past and current observations; S: chooses the next inspection; N: rewrites notes across inspections; M: uses predicted masks. CoT-RVS denotes its online variant.}
\label{tab:prior}
\begin{tabular*}{\linewidth}{@{\extracolsep{\fill}}lccccc@{}}
\toprule
Method & TF & C & S & N & M \\
\midrule
SAMWISE~\cite{cuttano2025samwise} & \rwno & \rwyes & \rwno & \rwno & \rwno \\
CoT-RVS~\cite{kao2026cotrvs} & \rwyes & \rwyes & \rwno & \rwno & \rwno \\
AgentRVOS~\cite{jin2026agentrvos} & \rwyes & \rwno & \rwno & \rwno & \rwyes \\
\midrule
\textbf{ReSight (Ours)} & \(\boldsymbol{\checkmark}\) & \(\boldsymbol{\checkmark}\) & \(\boldsymbol{\checkmark}\) & \(\boldsymbol{\checkmark}\) & \(\boldsymbol{\checkmark}\) \\
\bottomrule
\end{tabular*}
\end{table}

\begin{figure*}[t]
\centering
\includegraphics[width=\textwidth]{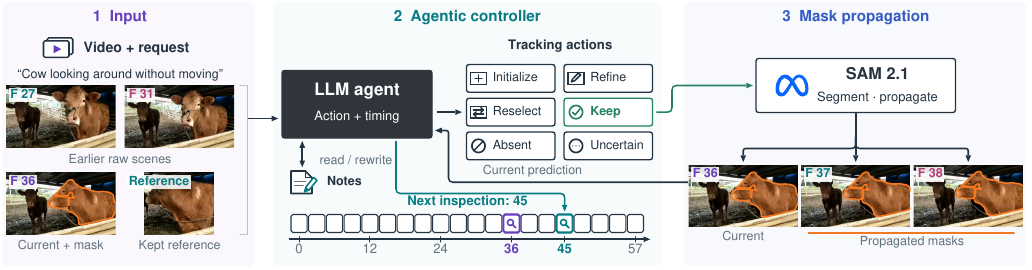}
\caption{ReSight agentic loop. A model-agnostic multimodal agent reads causal visual evidence and written notes, chooses a tracking action, and schedules the next inspection. SAM~2.1 returns the current prediction for inspection and propagates masks between checks.}
\label{fig:pipeline}
\end{figure*}

\section{Problem Setting}
\label{sec:problem-setting}
Let $x_0,\ldots,x_{T-1}$ be the frames of a video and let $q$ be the referring expression. The goal is to predict a binary mask $\hat{y}_t\in\{0,1\}^{H\times W}$ for each frame $t$, marking the visible pixels of the described target. When the expression refers to several objects, the output is the union of their masks. An empty mask represents the absence of any visible target. The original expression remains fixed throughout the video.

We consider sequential inference: a prediction at frame $t$ uses the expression, observations up to and including the current frame, and state retained from earlier decisions. Neither the agent nor the tracker receives ground-truth annotations, and previously emitted predictions remain unchanged. Some expressions may remain ambiguous until a particular movement or interaction is observed. The system must therefore work with the evidence available at the current frame and may revise its target choice for subsequent frames as more evidence appears.

The tracker produces a mask for every frame, while the agent is consulted at inspection indices $0=\tau_0<\cdots<\tau_{K-1}<T$. At each inspection, the observation $o_{\tau_k}$ contains the current frame, predicted masks, tracking state, and selected earlier visual evidence. The agent's decision process $\mathcal{A}$ is summarized by
\begin{equation}
(a_k,m_k,\tau_{k+1})=\mathcal{A}(q,o_{\tau_k},m_{k-1}),
\label{eq:agent-decision}
\end{equation}
where $a_k$ is the tracking intervention, $m_k$ contains the updated written notes, and $\tau_{k+1}$ specifies the next inspection. The notes are separate from the tracker's visual state and are initially empty. The next index must satisfy $\tau_k<\tau_{k+1}\leq T$; choosing $T$ ends further inspection while tracking continues through the remaining frames.

This setting links two decisions: how to respond to the current evidence and when to look again. The tracker applies the chosen intervention and continues producing masks between inspections, while the notes carry the agent's observations and unresolved questions into its next decision. The following section describes the tools and interactions used to carry out this process.

\section{Agentic Tracking Framework}
\label{sec:method}

The framework implements the decision process in Eq.~\ref{eq:agent-decision} through a multimodal language agent and a promptable video tracker. We use SAM~2.1 for segmentation and mask propagation~\cite{ravi2024sam2}, with no task-specific training of either component. The agent handles visual interpretation, tracking interventions, written memory, and inspection timing, while the tracker produces a prediction for every frame. Figure~\ref{fig:pipeline} shows how these components interact.

\subsection{Visual Evidence at an Inspection}
At each inspection, the agent receives the original expression, the current RGB frame, the predicted union mask, and separate overlays for active tracks. The accompanying context identifies each track and indicates whether it is active and whether its mask is nonempty. Showing the raw image alongside the masks lets the agent consider both the selected individual and the quality of its visible outline. The agent is instructed to segment visible target pixels and to avoid treating a nonempty mask as proof that the correct object is being followed.

For inspections after the first, the visual history contains the previous inspection frame and the midpoint frame $\lfloor(\tau_{k-1}+\tau_k)/2\rfloor$, with duplicate frames omitted. This provides recent scene context without supplying future images. After a \emph{keep} decision, the system also retains the first and most recent crop of that track as appearance references. These crops come from earlier predictions, so even a clear crop can show the wrong object~\cite{razmara2026safettaselectiveagreementawarefusion}. They provide evidence for comparison rather than a fixed identity label.

\subsection{Tracking Actions and Reconsideration}
The agent assigns a persistent identifier to each selected individual and manages a separate tracking state for it. Its decisions use six actions. \emph{Initialize} starts an inactive track with one positive point. \emph{Refine} adds points to correct the current mask, while \emph{reselect} replaces that track's state and selects a target again using at least one positive point. \emph{Keep} expresses acceptance of a nonempty mask. \emph{Absent} clears the track and produces empty predictions until it is initialized again. \emph{Uncertain} leaves the existing track unchanged. Tracks omitted from a decision also continue unchanged, and the output for multiple targets is the union of their individual masks.

Spatial edits use at most three positive and three negative points per target. Positive points indicate visible target regions, while negative points exclude unwanted regions such as nearby objects or background. Coordinates are normalized with respect to the full current image and mapped back to its pixel coordinates before being passed to the tracker. Refinement retains earlier prompts on the same frame, while reselection resets the selected track. This separates correcting an object's outline from changing which object is followed.

When an inspection applies an initialization, refinement, or reselection, the agent can inspect the resulting masks in one additional call on the same frame. It may accept the update or issue another action. There are at most two calls per inspection, and a correction made in the second call is applied without another review. The agent's notes are updated between these calls, so the review receives its latest account of the decision. The controller validates the actions, points, and inspection schedule; an invalid decision stops the run.

\subsection{Editable Written Memory}
The agent's written memory is stored in a Markdown document beneath the unchanged original expression. Each response supplies complete replacement notes, which are saved and provided to the next call, including a review on the same frame. The agent can revise or remove earlier claims after any action, including \emph{absent} or \emph{uncertain}. Memory therefore records its current understanding rather than accumulating a fixed account of every earlier decision. The notes carry information across inspections much as Reflexion carries written feedback across trials~\cite{shinn2023reflexion}.

The prompt recommends approximately 200 words organized around identity cues, the latest observation, distractors, uncertainty, and a search plan. These headings guide the writing without imposing a fixed identity schema. The agent is asked to distinguish observations from hypotheses, revise outdated claims, and reconsider earlier notes when they conflict with the current images. For example, a previous location can bias recognition after the target moves~\cite{razmara2026diagnosing}. Written notes and reference crops remain model-generated evidence; recording a judgment does not independently verify it.

\subsection{Choosing the Next Inspection}
Alongside its tracking actions and notes, the agent returns the next inspection index and a short explanation of its choice. It receives the current frame index, the previous inspection index, and the total number of frames. The prompt encourages earlier checks when identity is uncertain, objects interact, or a target may disappear or reappear, while allowing longer intervals when the observed track appears stable. Indices refer to positions in the frame sequence.

Any later index satisfying the constraint in Sec.~\ref{sec:problem-setting} is allowed, including $T$ to end further inspections. There is no maximum gap, periodic override, automatic mask-triggered check, or forced final inspection. If the agent reviews an update on the same frame, the next index returned by that review replaces the initial proposal. The final decision therefore determines both the tracking state used for subsequent frames and when the agent will examine it again.

\begin{figure*}[t]
\centering
\includegraphics[width=\textwidth]{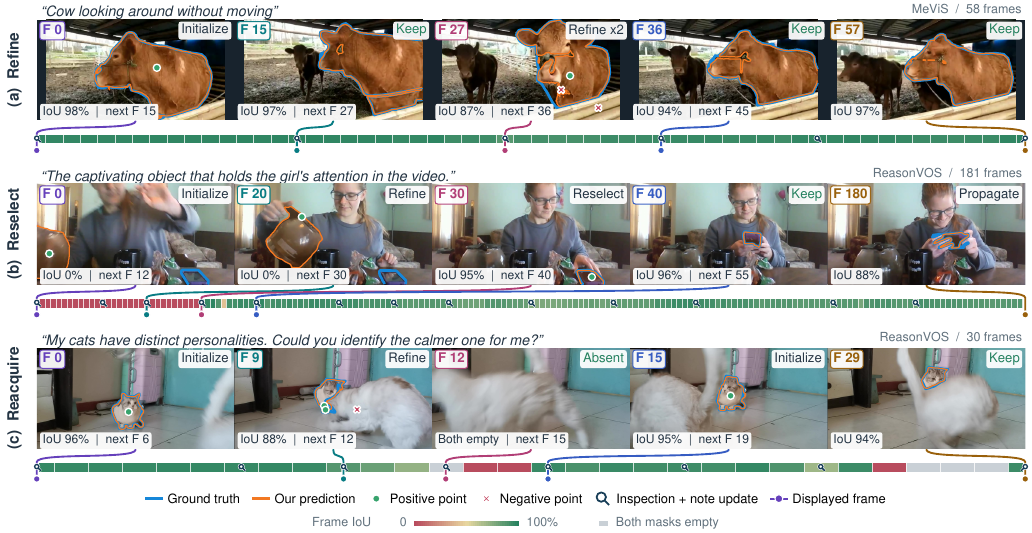}
\caption{Three recorded agent trajectories: (a) mask refinement, (b) target reselection, and (c) reacquisition after occlusion. Badges show frame indices, actions, and the next check chosen after review. Timeline cells show each frame's IoU. Time progresses left to right.}
\label{fig:success-timelines}
\end{figure*}

\section{Experimental Design}
\label{sec:experimental-design}
We study the framework across reasoning-oriented descriptions, motion-based references, and longer videos with changing target visibility. The evaluation uses ReasonVOS and the public releases of MeViS v2 and Long-RVOS. The following subsections describe the data, agent configuration, metrics, and comparison settings.

\subsection{Datasets}
\textbf{ReasonVOS.} ReasonVOS contains 91 videos drawn from BURST, VIPSeg, MOSE, and MeViS, with descriptions that require interpreting actions, relationships, and implicit requests~\cite{bai2024videolisa}. We use the released video frames and annotations. The original referring expression is supplied to the agent, while annotation masks and dataset object identifiers are reserved for evaluation.

\textbf{MeViS.} MeViS emphasizes motion and interactions among visually similar objects~\cite{ding2023mevis}. We use the text-guided setting of MeViS v2 and its publicly annotated validation split, containing 50 videos and 907 expressions~\cite{ding2025mevisv2}. As in generalized referring segmentation~\cite{liu2023gres}, the updated dataset supports descriptions referring to multiple objects or no matching target. When nothing matches, an empty mask signals abstention in visual grounding~\cite{azizi2026pointing}. When an expression refers to several objects, their annotation masks are combined for scoring, consistent with the framework's union output.

\textbf{Long-RVOS.} Long-RVOS extends evaluation to longer sequences with occlusion, disappearance, reappearance, and scene changes~\cite{liang2026longrvos}. We use its test split for benchmark, and validation split for ablation studies. Its static, dynamic, and hybrid descriptions test appearance, motion, and their combination. Predictions are scored against the released annotations at their original resolution.

\subsection{Agent and API Configuration}
We access GPT-6 Luna through OpenAI's official API with low reasoning effort and a 4,096-token output limit per call. The tools described in Sec.~\ref{sec:method} are exposed through a JSON schema that constrains the agent's structured output. The agent returns its chosen actions and arguments in this format, together with updated memory and the next inspection index. The controller parses and validates the response, executes the requested actions, and provides the resulting masks for review.

Point coordinates refer to the full current image, with the origin at the top left. For a frame of width $W$ and height $H$, the controller maps each normalized point $(x,y)\in[0,1]^2$ to pixel coordinates $(x(W-1),\,y(H-1))$. Positive and negative points become foreground and background prompts for SAM~2.1 Hiera Large, which runs at a 1024-pixel internal resolution with float32 inference. The same action interface, memory format, and scheduling rule are used across datasets. Ground-truth masks are reserved for evaluation.

\subsection{Evaluation Metrics}
We report region similarity $\mathcal{J}$, boundary accuracy $\mathcal{F}$, and their average $\mathcal{J}\&\mathcal{F}$. Region similarity measures intersection over union between predicted and annotated masks, while boundary accuracy measures contour agreement. We use the released evaluation functions at the original annotation resolution. Frame scores are averaged within each recorded trial before computing the corresponding dataset summary. For temporal evaluation, let $V$ and $\hat{V}$ denote the sets of frames in which the annotated and predicted targets are present. Following Long-RVOS~\cite{liang2026longrvos}, temporal IoU and spatiotemporal IoU are
\begin{equation}
\begin{aligned}
t\mathrm{IoU} &= \frac{|V\cap\hat{V}|}{|V\cup\hat{V}|} \qquad
v\mathrm{IoU} &= \frac{\sum_{t\in V\cap\hat{V}}\mathcal{J}_t}{|V\cup\hat{V}|}
\end{aligned}
\label{eq:temporal-metrics}
\end{equation}
Both scores are one when the temporal union is empty. Here, $v\mathrm{IoU}$ averages spatial overlap over the temporal union; it is not a ratio of total pixel volumes. The temporal metrics are reported where complete corresponding summaries are available.

\subsection{Quantitative Comparison}
Tables~\ref{tab:results} and~\ref{tab:longrvos-results} combine our results with published measurements under their reported configurations. Table~\ref{tab:results} identifies each method's primary MLLM and reports J\&F, J, and F; the dagger denotes our online CoT-RVS reproduction with Luna. Table~\ref{tab:longrvos-results} reports J\&F, $t\mathrm{IoU}$, and $v\mathrm{IoU}$, with unavailable metrics left as dashes.

\begin{table*}[t]
\centering
\small
\setlength{\tabcolsep}{4pt}
\renewcommand{\arraystretch}{1.00}
\setlength{\aboverulesep}{0.3ex}
\setlength{\belowrulesep}{0.3ex}
\caption{Results on ReasonVOS and MeViS. All scores are percentages; dash denotes an unavailable entry. Rows are the reported numbers. $\dagger$: our reproduction.. Bold marks the best in each column.}
\label{tab:results}
\begin{tabular*}{\textwidth}{@{\extracolsep{\fill}}ll*{6}{r}@{}}
\toprule
 & & \multicolumn{3}{c}{\textbf{ReasonVOS}} & \multicolumn{3}{c}{\textbf{MeViS}} \\
\cmidrule(lr){3-5}\cmidrule(l){6-8}
Method & Primary MLLM & $\mathcal{J}\&\mathcal{F}$ & $\mathcal{J}$ & $\mathcal{F}$ & $\mathcal{J}\&\mathcal{F}$ & $\mathcal{J}$ & $\mathcal{F}$ \\
\midrule
VideoLISA~\cite{bai2024videolisa,jin2026agentrvos} & LLaVA-Phi-3-V & 47.5 & 45.1 & 49.9 & 44.4 & 41.3 & 47.6 \\
CoT-RVS~\cite{kao2026cotrvs} & LLaVA1.5-7B & 52.0 & 49.5 & 54.5 & 45.9 & 42.7 & 49.1 \\
CoT-RVS$^{\dagger}$ & GPT-6 Luna & 57.7 & 54.9 & 60.5 & 54.8 & 51.3 & 58.2 \\
AgentRVOS~\cite{jin2026agentrvos} & GPT-5 & 75.5 & 73.1 & 78.0 & 73.1 & 70.4 & 75.7 \\
TCoVP~\cite{wen2026tcovp} & Qwen3-VL-4B & 72.1 & 69.1 & 75.0 & 59.5 & 56.3 & 62.6 \\
\midrule
\textbf{ReSight (Ours)} & \textbf{GPT-6 Luna} & \textbf{79.6} & \textbf{76.5} & \textbf{82.7} & \textbf{88.1} & \textbf{87.2} & \textbf{89.0} \\
\bottomrule
\end{tabular*}
\end{table*}

\begin{table}[t]
\centering
\small
\setlength{\tabcolsep}{2pt}
\renewcommand{\arraystretch}{1.00}
\setlength{\aboverulesep}{0.3ex}
\setlength{\belowrulesep}{0.3ex}
\caption{Results on Long-RVOS, grouped by reported metrics. All scores are percentages; baselines are reported numbers. Bold marks the best in each column.}
\label{tab:longrvos-results}
\begin{tabular*}{\linewidth}{@{\extracolsep{\fill}}lrrr@{}}
\toprule
Method & $\mathcal{J}\&\mathcal{F}$ & $t\mathrm{IoU}$ & $v\mathrm{IoU}$ \\
\midrule
VideoLISA~\cite{bai2024videolisa} & 14.0 & 69.0 & 8.1 \\
SAMWISE~\cite{cuttano2025samwise} & 40.9 & 66.6 & 31.1 \\
ReferMo~\cite{liang2026longrvos} & 52.9 & 73.6 & 45.2 \\
TCoVP~\cite{wen2026tcovp} & 65.1 & \textemdash & \textemdash \\
\midrule
\textbf{ReSight (Ours)} & \textbf{77.1} & \textbf{80.5} & \textbf{64.7} \\
\bottomrule
\end{tabular*}
\end{table}

\section{Results and Analysis}
\label{sec:results}

\subsection{ReasonVOS and MeViS}
Table~\ref{tab:results} reports results on reasoning-oriented and motion-based requests. Our framework achieves \textbf{79.6\%} J\&F on ReasonVOS, with 76.5\% J and 82.7\% F, and \textbf{88.1\%} J\&F on MeViS, with 87.2\% J and 89.0\% F, across 50 MeViS videos. The published online CoT-RVS configuration with LLaVA1.5-7B reports 52.0\% J\&F on ReasonVOS and 45.9\% on MeViS. Our reproduction with Luna reports 57.7\% J\&F, 54.9\% J, and 60.5\% F on ReasonVOS, and 54.8\% J\&F, 51.3\% J, and 58.2\% F on MeViS. Using the same MLLM removes the language-model difference, while tools, and call allowances remain distinct. The two datasets probe complementary challenges: interpreting implicit requests and following motion-dependent references among similar objects.

\subsection{Long-RVOS and Temporal Consistency}
Table~\ref{tab:longrvos-results} extends the analysis to longer sequences. Our framework reports \textbf{77.1\%} $\mathcal{J}\&\mathcal{F}$ across  Long-RVOS videos, with 80.5\% $t\mathrm{IoU}$ and 64.7\% $v\mathrm{IoU}$. The listed TCoVP configuration reports 65.1\% J\&F, with temporal metrics unavailable. ReferMo reports 52.9\% J\&F, 73.6\% $t\mathrm{IoU}$, and 45.2\% $v\mathrm{IoU}$ in the published comparison.
Temporal IoU measures whether the target is predicted to be present at the appropriate times, while $v\mathrm{IoU}$ also reflects spatial overlap. Reporting both distinguishes sustained predicted presence from accurate localization, as illustrated by the identity-confusion case below.

\subsection{Interpreting the Results}
The recorded trajectories illustrate how the agent can intervene during tracking. Each inspection connects the current prediction to the original request and gives the agent an opportunity to correct its interpretation. Mask feedback makes the effect of a point prompt visible, allowing an incomplete or misplaced selection to be reconsidered. Recent visual history provides evidence about motion and interactions, and written memory carries identity cues and unresolved questions between inspections.

A ReasonVOS request asking for a suitable vehicle for a family trip, for example, achieves 98.7\% $\mathcal{J}\&\mathcal{F}$. This illustrates the framework's ability to connect an implicit request to a concrete visual target. The aggregate comparisons characterize the complete framework under the evaluation protocol in Sec.~\ref{sec:experimental-design}. They do not isolate the effects of memory, feedback, or inspection timing; determining the contribution of each component requires matched ablations.

Figure~\ref{fig:success-timelines} connects three recorded trajectories to the agent's actions and inspection choices. The agent updates its written notes at every inspection, including same-frame reviews, so each magnifier marks both inspection and note updating. In the phone example, the agent replaces a coffee-pot selection with the intended phone at frame 30; mask IoU rises from 0\% at frame 29 to 94.8\% at frame 30. The cat example shows a different intervention: the agent marks the target as absent during occlusion and initializes it again at frame 15 after it reappears. The complete timelines retain the errors between the displayed frames and place these interventions in the context of each video.

\subsection{Failure Cases and Hypotheses}
\begin{figure*}[t]
\centering
\includegraphics[width=\textwidth]{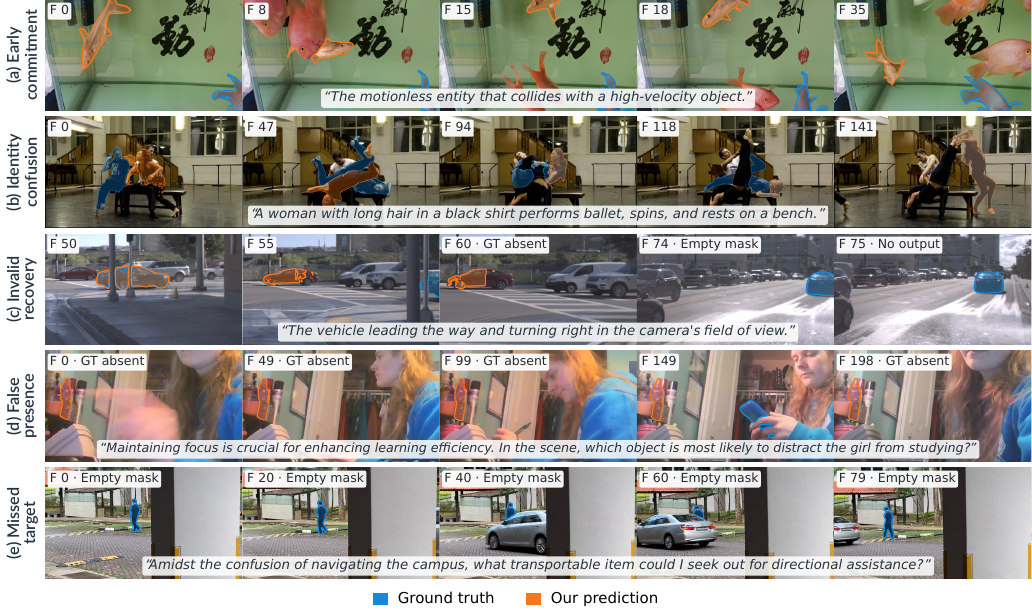}
\caption{Five failure modes, with time progressing from left to right and original expressions. F denotes the frame index.}
\label{fig:failure-cases}
\end{figure*}

Figure~\ref{fig:failure-cases} groups recorded examples by five failure modes, with five frames progressing from left to right in each row. The original expression overlays the bottom of each row, and frame badges combine the benchmark index with the prediction status. The additional frames distinguish an incorrect target choice, loss of a visible target, and an invalid attempt to recover it.

\textbf{Early commitment.} In the ReasonVOS aquarium sequence in Fig.~\ref{fig:failure-cases}(a), the agent follows the wrong fish for a request defined by a collision, yielding 0\% $\mathcal{J}\&\mathcal{F}$. It may commit before the interaction identifies the target, then retain a plausible but incorrect selection during later checks.

\textbf{Identity confusion.} In the Long-RVOS sequence in Fig.~\ref{fig:failure-cases}(b), the agent follows the other dancer before recovering the intended target. Similar clothing and coordinated movements may explain the initial confusion. Despite 100\% temporal IoU, the trial scores 47.0\% $\mathcal{J}\&\mathcal{F}$, showing that predicted presence can conceal an identity error.

\textbf{Invalid recovery action.} In the ReasonVOS car sequence in Fig.~\ref{fig:failure-cases}(c), the mask is empty at frame 74. At frame 75, the agent tries to initialize the track that suggests confusion between mask visibility and track state, motivating state-dependent action constraints.

\textbf{Visibility errors.} Figure~\ref{fig:failure-cases}(d) shows false presence: the agent predicts a bottle when the annotated target is absent in several displayed frames, and continues following the bottle when the target phone becomes visible. Figure~\ref{fig:failure-cases}(e) shows the complementary error: the annotated person is visible, but the agent produces empty masks. Both trials score 0\% $\mathcal{J}\&\mathcal{F}$. These cases distinguish predicting the wrong object from failing to acquire a visible target.

\section{Ablation Studies and Discussion}
\label{sec:discussion}
We examine whether later actions improve on initial grounding, how inspection timing trades accuracy against model calls, and what written notes and same-frame review contribute. Comparisons share the same expressions within each study. The studies use different prompts, reasoning settings, and controllers, so their absolute scores are not pooled. All original trial outcomes remain in the means, with saved predictions retained and missing predictions scored as empty masks.

\subsection{Later Actions with an Open Model}
\label{sec:qwen-ablation}
We use Qwen3-VL-8B-Instruct for a locally controlled study with greedy decoding. A local model gives explicit control over decoding and the inference environment. To hold initialization fixed, the grounding-only variant replays the full loop's recorded frame-zero decisions, including review, and then propagates without later actions. Both use the same SAM~2.1 Hiera Large tracker and same validation rule. The study covers fixed sets of 91 ReasonVOS and 50 MeViS videos, one expression per video.

Later actions provide the clearest controlled gain (Table~\ref{tab:qwen-components}). On ReasonVOS, the full loop improves J\&F by \textbf{7.5 percentage points} over grounding-only (paired 95\% CI $[2.7,12.7]$), and MeViS gains 2.0 points ($[-4.3,8.5]$). Fixed timing spaces the same number of inspections as the full loop uniformly, making it a control setup. Removing notes leaves visual history, reference crops, and tracker state available; notes are cleared at each new inspection, while same-frame review retains that inspection's notes. This study supports a benefit from acting on later evidence on ReasonVOS without establishing that every component consistently helps.

\begin{table}[t]
\centering
\small
\setlength{\tabcolsep}{4pt}
\begin{tabular*}{\linewidth}{@{\extracolsep{\fill}}lrr@{}}
\toprule
Variant & ReasonVOS & MeViS \\
\midrule
Full loop & \textbf{38.5} & 40.8 \\
Grounding only & 31.0 & 38.8 \\
Fixed timing & 38.0 & 41.8 \\
No written notes & 35.7 & 41.7 \\
No same-frame review & 38.3 & \textbf{43.2} \\
\bottomrule
\end{tabular*}
\caption{Qwen3-VL-8B component study: J\&F (\%) on fixed ReasonVOS and MeViS video sets. Grounding-only shares initialization and review with full; no-review omits frame-zero review.}
\label{tab:qwen-components}
\end{table}

\subsection{Inspection Scheduling on Long-RVOS}
\label{sec:scheduling-ablation}
We compare adaptive inspection with fixed timing and an empty-mask trigger using Luna, with and without a total call cap (Table~\ref{tab:scheduling-capped}). Each study fixes its expressions before scoring and shares the tracker, point actions, written notes, reference crops, causal history, and at most two decision rounds per inspection across policies. All physical requests, including same-frame reviews, count toward the reported totals. The uncapped study uses a matched Long-RVOS subset, with fixed inspection at every frame. The capped study evaluates one expression per video across 112 Long-RVOS videos, using fixed inspection intervals with a possible review at each check. In both settings, triggered inspection checks frame zero and subsequently empty masks, while adaptive inspection follows the agent's next-check proposal. Reviews and unsuccessful requests consume the cap $B$, and propagation continues after exhaustion; equal caps match maximum allowances rather than actual calls.

Without a total cap, adaptive inspection exceeds framewise fixed inspection by \textbf{6.8 J\&F points} while using \textbf{92.7\% fewer physical calls}, and exceeds the empty-mask trigger by 12.7 points. These observations suggest that informative checks can be preferable to checking every frame, which creates opportunities for both useful corrections and harmful edits. Under caps 8 and 32, adaptive minus fixed is $-0.8$ points (95\% CI $[-6.0,4.3]$) and $-0.5$ ($[-4.8,3.7]$), respectively. The observed means are close, but the intervals establish neither superiority nor equivalence. Adaptive inspection exceeds the empty-mask trigger by 9.4 and 8.9 points at the two caps; the cap-32 interval is $[4.0,13.8]$. Together, the settings illustrate the tradeoff between supervision availability and inspection timing.

\begin{table}[t]
\centering
\small
\setlength{\tabcolsep}{4pt}
\begin{tabular*}{\linewidth}{@{\extracolsep{\fill}}lrrr@{}}
\toprule
Policy & Cap & J\&F & Calls \\
\midrule
Fixed (every frame) & None & 48.6 & 328.9 \\
Empty-mask trigger & None & 42.8 & 4.1 \\
Adaptive (ours) & None & \textbf{55.5} & 23.9 \\
\midrule
Fixed & 8 & \textbf{49.7} & 6.9 \\
Empty-mask trigger & 8 & 39.4 & 6.0 \\
Adaptive (ours) & 8 & 48.9 & 7.8 \\
\midrule
Fixed & 32 & \textbf{53.1} & 26.0 \\
Empty-mask trigger & 32 & 43.8 & 15.2 \\
Adaptive (ours) & 32 & 52.6 & 26.2 \\
\bottomrule
\end{tabular*}
\caption{Long-RVOS scheduling with and without total call caps. Uncapped results use a different subset from the capped study. J\&F is a percentage, and calls are mean requests per video, including reviews. Bold marks the highest mean within each setting.}
\label{tab:scheduling-uncapped}
\label{tab:scheduling-capped}
\end{table}

\subsection{Written Notes and Same-Frame Review}
\label{sec:notes-review-ablation}
A study on Long-RVOS varies written notes and review with Luna. All arms retain causal raw visual history and crops, so no-notes does not mean no visual memory. The notes main effect, averaged over review settings, is $+3.1$ J\&F points (95\% CI $[-2.3,8.5]$). Review is $-1.4$ ($[-6.8,4.2]$), and the notes--review interaction is $+0.1$ ($[-8.2,8.3]$). Notes have a positive observed effect under both review settings. Without review, the notes-enabled arm has the highest mean (56.4\%). Competition between same-frame verification and later observations is therefore a plausible explanation for mixed review outcomes.

\begin{table}[t]
\centering
\small
\setlength{\tabcolsep}{4pt}
\begin{tabular*}{\linewidth}{@{\extracolsep{\fill}}llrr@{}}
\toprule
Notes & Review & J\&F & Calls \\
\midrule
Yes & Yes & 55.1 & 30.3 \\
No & Yes & 52.0 & 29.6 \\
Yes & No & \textbf{56.4} & 30.2 \\
No & No & 53.4 & 28.4 \\
\bottomrule
\end{tabular*}
\caption{Notes/review ablation on Long-RVOS videos. J\&F is a percentage; calls are the number of requests per video.}
\label{tab:notes-review}
\end{table}

Taken together, the experiments support acting on later evidence beyond the initial selection, while showing that the benefit depends on how supervision is used. Adaptive inspection improves the uncapped subset result with fewer calls than framewise inspection, and its capped means are close to fixed timing. Written notes have a positive observed effect, while review trades same-frame verification against later observations. These findings motivate tracking policies that reconsider identity when new evidence becomes useful and balance correction opportunities against the risk of unnecessary edits.

\section{Conclusion}
\label{sec:conclusion}
We presented a training-free agentic framework that equips a multimodal language model with tools to look, track, and reconsider during referring video object segmentation. The agent uses current and past images, mask feedback, and editable notes to revise its tracking decisions and choose when to inspect again, while the tracker produces a mask for every frame. The framework achieves 79.6\% $\mathcal{J}\&\mathcal{F}$ on ReasonVOS, 88.1\% on MeViS, and 77.1\% on Long-RVOS. Controlled analyses support acting on later evidence. Adaptive inspection achieves higher accuracy with fewer calls than framewise inspection in uncapped settings, while capped comparisons do not establish an advantage over fixed timing. The uncertain effects of notes and same-frame review motivate policies that balance identity reconsideration and timely correction against unnecessary interventions.

\paragraph{Code availability.}
We will make the ReSight code publicly available upon publication of the paper.

\section*{LLM Usage Statement}
GPT-6 Luna and Qwen3-VL-8B-Instruct are used as multimodal agents for the framework's tracking decisions, written memory updates, and inspection scheduling. OpenAI Codex assisted with implementation, literature searches, manuscript drafting and language editing, and code for figures and visualizations. The figure images and masks come from the recorded datasets and experiment outputs. The authors are responsible for the submitted content, including its accuracy, attribution, and interpretation.

{\small
\bibliographystyle{ieeenat_fullname}
\bibliography{main}

@inproceedings{ding2023mevis,
  title={{MeViS}: A Large-Scale Benchmark for Video Segmentation with Motion Expressions},
  author={Ding, Henghui and Liu, Chang and He, Shuting and Jiang, Xudong and Loy, Chen Change},
  booktitle={Proceedings of the IEEE/CVF International Conference on Computer Vision},
  pages={2694--2703},
  year={2023},
  url={https://arxiv.org/abs/2308.08544}
}

@inproceedings{liang2026longrvos,
  title={{Long-RVOS}: A Comprehensive Benchmark for Long-term Referring Video Object Segmentation},
  author={Liang, Tianming and Jiang, Haichao and Yang, Yuting and Tan, Chaolei and Li, Shuai and Zheng, Wei-Shi and Hu, Jian-Fang},
  booktitle={Proceedings of the IEEE/CVF Conference on Computer Vision and Pattern Recognition},
  year={2026},
  url={https://openaccess.thecvf.com/content/CVPR2026/html/Liang_Long-RVOS_A_Comprehensive_Benchmark_for_Long-term_Referring_Video_Object_Segmentation_CVPR_2026_paper.html}
}

@inproceedings{ravi2024sam2,
  title={{SAM} 2: Segment Anything in Images and Videos},
  author={Ravi, Nikhila and Gabeur, Valentin and Hu, Yuan-Ting and Hu, Ronghang and Ryali, Chaitanya and others},
  booktitle={International Conference on Learning Representations},
  year={2025},
  url={https://proceedings.iclr.cc/paper_files/paper/2025/hash/45c1f6a8cbf2da59ebf2c802b4f742cd-Abstract-Conference.html}
}

@inproceedings{wu2023onlinerefer,
  title={{OnlineRefer}: A Simple Online Baseline for Referring Video Object Segmentation},
  author={Wu, Dongming and Wang, Tiancai and Zhang, Yuang and Zhang, Xiangyu and Shen, Jianbing},
  booktitle={Proceedings of the IEEE/CVF International Conference on Computer Vision},
  pages={2761--2770},
  year={2023},
  url={https://arxiv.org/abs/2307.09356}
}

@inproceedings{cuttano2025samwise,
  title={{SAMWISE}: Infusing Wisdom in {SAM2} for Text-Driven Video Segmentation},
  author={Cuttano, Claudia and Trivigno, Gabriele and Rosi, Gabriele and Masone, Carlo and Averta, Giuseppe},
  booktitle={Proceedings of the IEEE/CVF Conference on Computer Vision and Pattern Recognition},
  pages={3395--3405},
  year={2025},
  url={https://arxiv.org/abs/2411.17646}
}

@inproceedings{jiang2026referagent,
  title={{Refer-Agent}: A Collaborative Multi-Agent System with Reasoning and Reflection for Referring Video Object Segmentation},
  author={Jiang, Haichao and Liang, Tianming and Zheng, Wei-Shi and Hu, Jian-Fang},
  booktitle={Proceedings of the IEEE/CVF Conference on Computer Vision and Pattern Recognition},
  pages={39508--39517},
  year={2026},
  url={https://arxiv.org/html/2602.03595v2}
}

@article{jin2026agentrvos,
  title={{AgentRVOS}: Reasoning over Object Tracks for Zero-Shot Referring Video Object Segmentation},
  author={Jin, Woojeong and Lee, Jaeho and Shin, Heeseong and Jang, Seungho and Heo, Junhwan and Kim, Seungryong},
  journal={arXiv preprint arXiv:2603.23489},
  year={2026},
  url={https://arxiv.org/abs/2603.23489}
}

@inproceedings{kao2026cotrvs,
  title={{CoT-RVS}: Zero-Shot Chain-of-Thought Reasoning Segmentation for Videos},
  author={Kao, Shiu-Hong and Tai, Yu-Wing and Tang, Chi-Keung},
  booktitle={International Conference on Learning Representations},
  year={2026},
  url={https://arxiv.org/html/2505.18561v4}
}

@inproceedings{bai2024videolisa,
  title={One Token to Seg Them All: Language Instructed Reasoning Segmentation in Videos},
  author={Bai, Zechen and He, Tong and Mei, Haiyang and Wang, Pichao and Gao, Ziteng and Chen, Joya and Liu, Lei and Zhang, Zheng and Shou, Mike Zheng},
  booktitle={Advances in Neural Information Processing Systems},
  volume={37},
  year={2024},
  url={https://proceedings.neurips.cc/paper_files/paper/2024/hash/0cf3e7eefb9d643e93e16ff1d94090a7-Abstract-Conference.html}
}

@inproceedings{botach2022mttr,
  title={End-to-End Referring Video Object Segmentation with Multimodal Transformers},
  author={Botach, Adam and Zheltonozhskii, Evgenii and Baskin, Chaim},
  booktitle={Proceedings of the IEEE/CVF Conference on Computer Vision and Pattern Recognition},
  pages={4985--4995},
  year={2022},
  url={https://arxiv.org/abs/2111.14821}
}

@inproceedings{wu2022referformer,
  title={Language as Queries for Referring Video Object Segmentation},
  author={Wu, Jiannan and Jiang, Yi and Sun, Peize and Yuan, Zehuan and Luo, Ping},
  booktitle={Proceedings of the IEEE/CVF Conference on Computer Vision and Pattern Recognition},
  pages={4974--4984},
  year={2022},
  url={https://arxiv.org/abs/2201.00487}
}

@inproceedings{lai2024lisa,
  title={{LISA}: Reasoning Segmentation via Large Language Model},
  author={Lai, Xin and Tian, Zhuotao and Chen, Yukang and Li, Yanwei and Yuan, Yuhui and Liu, Shu and Jia, Jiaya},
  booktitle={Proceedings of the IEEE/CVF Conference on Computer Vision and Pattern Recognition},
  pages={9579--9589},
  year={2024},
  url={https://arxiv.org/abs/2308.00692}
}

@inproceedings{yan2024visa,
  title={{VISA}: Reasoning Video Object Segmentation via Large Language Models},
  author={Yan, Cilin and Wang, Haochen and Yan, Shilin and Jiang, Xiaolong and Hu, Yao and Kang, Guoliang and Xie, Weidi and Gavves, Efstratios},
  booktitle={European Conference on Computer Vision},
  year={2024},
  url={https://arxiv.org/abs/2407.11325}
}

@inproceedings{cheng2022xmem,
  title={{XMem}: Long-Term Video Object Segmentation with an Atkinson--Shiffrin Memory Model},
  author={Cheng, Ho Kei and Schwing, Alexander G.},
  booktitle={European Conference on Computer Vision},
  year={2022},
  url={https://arxiv.org/abs/2207.07115}
}

@inproceedings{cheng2024cutie,
  title={Putting the Object Back into Video Object Segmentation},
  author={Cheng, Ho Kei and Oh, Seoung Wug and Price, Brian and Lee, Joon-Young and Schwing, Alexander},
  booktitle={Proceedings of the IEEE/CVF Conference on Computer Vision and Pattern Recognition},
  pages={3151--3161},
  year={2024},
  url={https://arxiv.org/abs/2310.12982}
}

@inproceedings{ding2025sam2long,
  title={{SAM2Long}: Enhancing {SAM} 2 for Long Video Segmentation with a Training-Free Memory Tree},
  author={Ding, Shuangrui and Qian, Rui and Dong, Xiaoyi and Zhang, Pan and Zang, Yuhang and Cao, Yuhang and Guo, Yuwei and Lin, Dahua and Wang, Jiaqi},
  booktitle={Proceedings of the IEEE/CVF International Conference on Computer Vision},
  pages={13614--13624},
  year={2025},
  url={https://arxiv.org/abs/2410.16268}
}

@article{carion2025sam3,
  title={{SAM} 3: Segment Anything with Concepts},
  author={Carion, Nicolas and Gustafson, Laura and Hu, Yuan-Ting and Debnath, Shoubhik and Hu, Ronghang and others},
  journal={arXiv preprint arXiv:2511.16719},
  year={2025},
  url={https://arxiv.org/abs/2511.16719}
}

@inproceedings{dai2026videosego3,
  title={{VideoSEG}-O3: A Multi-turn Reinforcement Learning Framework for Reasoning Video Object Segmentation},
  author={Dai, Ming and Yang, Sen and Duan, Boqiang and Tong, Boyuan and Zhuang, Jiedong and Yang, Wankou and Wang, Jingdong},
  booktitle={Proceedings of the 43rd International Conference on Machine Learning},
  series={Proceedings of Machine Learning Research},
  volume={306},
  pages={22590--22616},
  year={2026},
  url={https://arxiv.org/html/2606.06819v1}
}

@article{wen2026tcovp,
  title={Think Visually Across Space and Time: Grounded Reasoning for Video Segmentation},
  author={Wen, Junwei and Miao, Deshui and Lu, Guangming and Yang, Ming-Hsuan and Li, Xin and Pei, Wenjie},
  journal={arXiv preprint arXiv:2610.25090},
  year={2026},
  url={https://arxiv.org/html/2610.25090v1}
}

@article{li2026reflextrack,
  title={{ReflexTrack}: A Feedback-Driven Agent for Training-Free Referring Video Object Segmentation},
  author={Li, Yuanjia and Xu, Tianyang and Zhou, Tao and Tang, Zhangyong and Wu, Xiao-Jun and Kittler, Josef},
  journal={arXiv preprint arXiv:2607.24098},
  year={2026},
  url={https://arxiv.org/html/2607.24098v1}
}

@article{ding2025mevisv2,
  title={{MeViS}: A Multi-Modal Dataset for Referring Motion Expression Video Segmentation},
  author={Ding, Henghui and Liu, Chang and He, Shuting and Ying, Kaining and Jiang, Xudong and Loy, Chen Change and Jiang, Yu-Gang},
  journal={IEEE Transactions on Pattern Analysis and Machine Intelligence},
  volume={47},
  number={12},
  pages={11400--11416},
  year={2025},
  doi={10.1109/TPAMI.2025.3600507},
  url={https://arxiv.org/abs/2512.10945}
}

@article{razmara2026safettaselectiveagreementawarefusion,
  title={SAFE-TTA: Selective Agreement-Aware Fusion for Enhanced Test-Time Augmentation},
  author={Razmara, Parsa and Azizi, Seyedarmin and Potraghloo, Erfan Baghaei and Rahman, Tawsifur and Tarkhan, Aliasghar},
  journal={arXiv preprint arXiv:2612.17013},
  year={2026}
}

@misc{razmara2026diagnosing,
      title={Diagnosing and Mitigating Context-Induced Failures in Personal Object Recognition with Vision-Language Models}, 
      author={Parsa Razmara and Seyedarmin Azizi and Sajjad Ghiasvand and Ardalan Aryashad and Tina Khezresmaeilzadeh},
      year={2026},
      eprint={2612.21065},
      archivePrefix={arXiv},
      primaryClass={cs.CV},
      url={https://arxiv.org/abs/2612.21065}, 
}

@article{azizi2026pointing,
  title={When Pointing Becomes Profiling: Social Bias and Refusal in Text-Steerable Visual Encoders},
  author={Azizi, Seyedarmin and Razmara, Parsa and Ghiasvand, Sajjad and Aryashad, Ardalan and Khezresmaeilzadeh, Tina},
  journal={arXiv preprint arXiv:2610.35017},
  year={2026}
}

@article{razmara2026skill,
  title={One Skill Takes Over: Clashing Agent Skills and a One-File Fix},
  author={Razmara, Parsa and Azizi, Seyedarmin and Aryashad, Ardalan},
  journal={arXiv preprint arXiv:2610.25064},
  year={2026}
}

@article{saadatinia2026circuitsteer,
  title={CircuitSteer: Geometrically aligned multi-layer steering via sparse autoencoder circuits},
  author={Saadatinia, Mehrshad and Razmara, Parsa and Aryashad, Ardalan and Abbasi, Ali and Azizi, Seyedarmin},
  journal={arXiv preprint arXiv:2608.05732},
  year={2026}
}

@article{azizi2026sharp,
  title={The sharp directions are against you: Curvature analysis of activation steering},
  author={Azizi, Seyedarmin and Fayyazi, Arya and Razmara, Parsa and Potraghloo, Erfan Baghaei and Kundu, Souvik and Pedram, Massoud},
  journal={arXiv preprint arXiv:2610.16084},
  year={2026}
}

@article{chen2023frugalgpt,
  title={Frugalgpt: How to use large language models while reducing cost and improving performance},
  author={Chen, Lingjiao and Zaharia, Matei and Zou, James},
  journal={arXiv preprint arXiv:2305.05176},
  year={2023}
}

@article{abdollahi2026hdlforge,
  title={HDLFORGE: A Two-Stage Multi-Agent Framework for Efficient Verilog Code Generation with Adaptive Model Escalation},
  author={Abdollahi, Armin and Shokoufa, Saeid and Ashrafi, Negin and Kamal, Mehdi and Pedram, Massoud},
  journal={arXiv preprint arXiv:2603.04646},
  year={2026}
}

@article{shokoufa2026multilevel,
  title={Multi-Level Modeling of Large Language Model Inference Latency and Energy via Hybrid Analytical--Machine-Learning Predictors},
  author={Shokoufa, Saeid and Sadeghi, Mohammad Erfan and Kamal, Mehdi and Pedram, Massoud},
  journal={arXiv preprint arXiv:2608.06723},
  year={2026}
}

@article{shinn2023reflexion,
  title={Reflexion: Language agents with verbal reinforcement learning},
  author={Shinn, Noah and Cassano, Federico and Gopinath, Ashwin and Narasimhan, Karthik and Yao, Shunyu},
  journal={Advances in neural information processing systems},
  volume={36},
  pages={8634--8652},
  year={2023}
}

@inproceedings{liu2023gres,
  title={Gres: Generalized referring expression segmentation},
  author={Liu, Chang and Ding, Henghui and Jiang, Xudong},
  booktitle={2023 IEEE/CVF Conference on Computer Vision and Pattern Recognition (CVPR)},
  pages={23592--23601},
  year={2023},
  organization={IEEE}
}
}
\clearpage
\setcounter{section}{0}
\setcounter{figure}{0}
\setcounter{table}{0}
\setcounter{equation}{0}
\setcounter{algorithm}{0}
\renewcommand{\theHsection}{supp.\Alph{section}}
\renewcommand{\theHfigure}{supp.\arabic{figure}}
\renewcommand{\theHtable}{supp.\arabic{table}}
\renewcommand{\theHequation}{supp.\arabic{equation}}
\renewcommand{\thesection}{\Alph{section}}
\renewcommand{\thefigure}{S\arabic{figure}}
\renewcommand{\thetable}{S\arabic{table}}
\renewcommand{\theequation}{S\arabic{equation}}
\renewcommand{\thealgorithm}{S\arabic{algorithm}}

\maketitlesupplementary

\section{Overview}
\label{sec:s-overview}
This supplement characterizes target visibility across the three benchmarks, documents the agent's inputs and actions, and shows how written notes and inspection timing are used in recorded runs. We then detail the controlled Qwen3-VL-8B-Instruct study and extend the paired comparison of the full loop and grounding-only to all 458 ReasonVOS expressions. The two variants share their frame-zero decisions. The full loop gains 8.2 J\&F points (paired 95\% CI $[4.1,12.4]$), with the largest observed gain when the target is visible at frame zero and the shared prediction is empty.

All analyses use saved runs and released annotations. Annotation masks are used for evaluation and visualization. Quoted instructions and model responses retain their wording and the omission markers shown in the supplied excerpts.

\section{Benchmark Characteristics}
\label{sec:s-data}
\begin{figure*}[t]
\centering
\includegraphics[width=\textwidth]{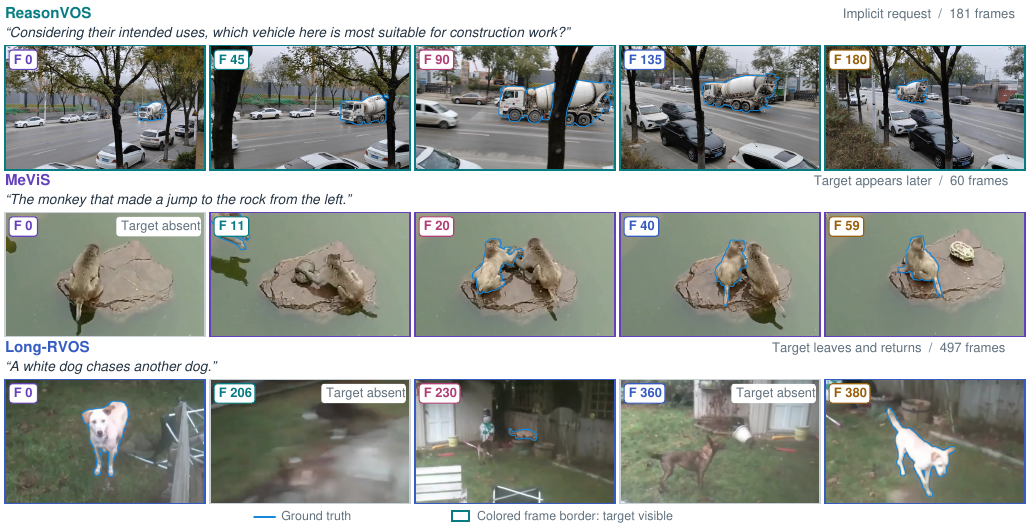}
\caption{Examples from ReasonVOS, MeViS, and Long-RVOS. Blue outlines show the annotation. Colored frame borders identify visible targets. The ReasonVOS request describes the object indirectly, the MeViS target enters at frame 11, and the Long-RVOS target disappears and reappears twice in the sequence shown.}
\label{fig:s-examples}
\end{figure*}

Figure~\ref{fig:s-examples} illustrates the reasoning, motion, and visibility challenges considered in Sec.~5.1 of the main paper.

\begin{figure*}[t]
\centering
\includegraphics[width=\textwidth]{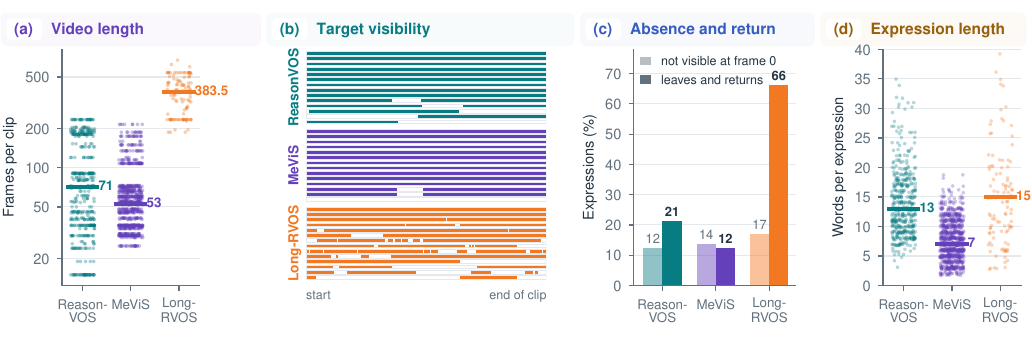}
\caption{Annotation statistics of Benchmarks (a) Clip lengths and medians. (b) Target visibility for 14 randomly sampled expressions per benchmark. Each row spans one clip in normalized benchmark-frame coordinates, with gaps marking empty annotation masks. (c) Separate shares of expressions with frame-zero absence and with at least one return. (d) Expression lengths and medians.}
\label{fig:s-datasets}
\end{figure*}

Let $G_t$ be the annotated mask for an expression at frame $t$, with $T$ benchmark frames. Target visibility and the number of returns are
\begin{align}
v &= \frac{1}{T}\sum_{t=0}^{T-1}\mathbf{1}[G_t\ne\emptyset],
\label{eq:s-visible}\\
r &= \big|\{\,t_1<t<T : G_{t-1}=\emptyset,\ G_t\ne\emptyset\,\}\big|,
\label{eq:s-returns}
\end{align}
where $t_1$ is the first frame with a nonempty annotation. Expressions with no visible target have $r=0$. This definition counts a transition back to visibility only after a target has appeared.

\textbf{Clip and expression length.} The median clip lengths in Fig.~\ref{fig:s-datasets} are 71, 53, and 383.5 frames for ReasonVOS, MeViS, and Long-RVOS, respectively, with one observation per expression. The longest Long-RVOS clip in this cohort spans 675 frames. Median expression lengths are 13, 7, and 15 words.

\textbf{Target visibility.} The annotated target is absent at frame zero in 12\% of ReasonVOS, 14\% of MeViS, and 17\% of Long-RVOS expressions. At least one return occurs in 21\%, 12\%, and 66\%, respectively. Long-RVOS expressions average 2.0 returns, with the target visible in 80\% of frames on average. Later inspections give the agent opportunities to initialize a target after it enters or to reconsider a selection after its visibility changes.

\section{Agent Interface}
\label{sec:s-interface}

\subsection{Sequential Inference}

Algorithm~\ref{alg:s-loop} summarizes the adaptive controller in Secs.~3 and 4 of the main paper. The tracker first produces the current mask $\hat{y}_t$. On an inspection frame, the agent observes the current prediction and causal visual evidence $o_t$ together with the expression $q$ and written notes $m$. It returns tracking actions $a$, replacement notes, and the next inspection index $\tau$. The controller applies the actions and, after a point edit, can request one same-frame review with the updated mask and notes. Predictions are emitted after these decisions and remain fixed thereafter.

\begin{algorithm}[t]
\caption{Adaptive inspection and mask propagation}
\label{alg:s-loop}
\begin{algorithmic}[1]
\Require Frames $x_0,\ldots,x_{T-1}$ and expression $q$
\State $m\gets$ empty notes, \quad $\tau\gets 0$
\For{$t=0,\ldots,T-1$}
    \State $\hat{y}_t\gets$ tracker prediction at frame $t$
    \If{$t=\tau$}
        \State $(a,m,\tau)\gets\mathcal{A}(q,o_t,m)$
        \State Apply $a$ and update $\hat{y}_t$
        \If{$a$ applies a point edit and review is enabled}
            \State Update $o_t$ with the edited prediction
            \State $(a,m,\tau)\gets\mathcal{A}(q,o_t,m)$
            \State Apply $a$ and update $\hat{y}_t$
        \EndIf
    \EndIf
    \State Emit $\hat{y}_t$
\EndFor
\end{algorithmic}
\end{algorithm}

\subsection{Instructions and Visual Evidence}

\begin{figure*}[t]
\centering
\includegraphics[width=\textwidth]{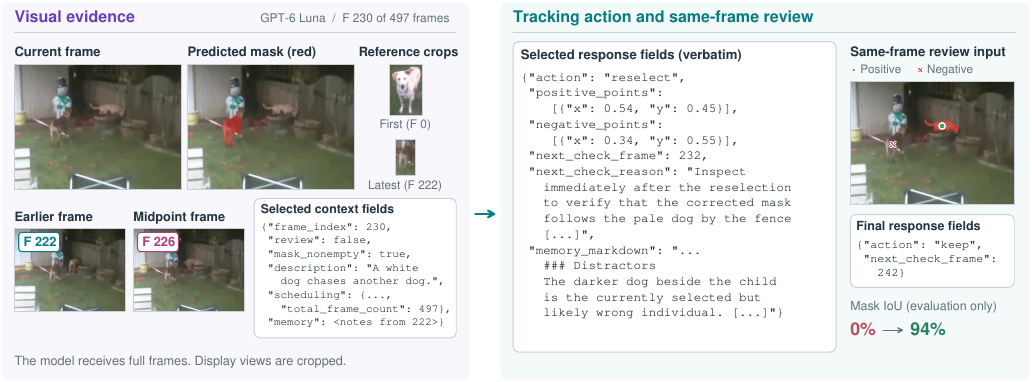}
\caption{A recorded Luna inspection at frame 230 of Long-RVOS video 2179ba2ef3 (497 frames). Left: the current RGB frame, prediction overlay, first and latest reference crops, earlier frames, and the context with the current written notes. Right: the agent reselects the pale dog by the fence with a positive and a negative point and proposes inspecting at frame 232. During review, it accepts the edited mask and schedules frame 242. This single-object controller returns the action fields directly.}
\label{fig:s-call}
\end{figure*}

Figure~\ref{fig:s-prompt} gives the shared multi-track instructions for the Luna benchmark runs and the controlled Qwen study. The instructions specify valid tracking actions, the structure of the written notes, and the information used to choose the next inspection. They contain no dataset-specific instructions. To resolve potential conflicts between instructions~\cite{razmara2026skill}, the prompt gives the original description priority over the agent's notes. The recorded call in Fig.~\ref{fig:s-call}, the notes in Fig.~\ref{fig:s-notes}, and the nine trajectories used in Fig.~\ref{fig:s-inspection}(c) use a single-object controller with the same notes and timing instructions. Its action instructions and response structure are specific to one tracked object.

Table~\ref{tab:s-inputs} lists the inputs to an inspection. Visual observations include RGB frames, predicted-mask overlays, and reference crops from earlier \emph{keep} decisions. The current and past observations are accompanied by benchmark frame indices. This lets the agent compare appearances and positions while restricting its evidence to the current and earlier frames. Ground-truth masks and dataset object identifiers are reserved for evaluation.

\begin{table}[t]
\centering
\small
\setlength{\tabcolsep}{4pt}
\begin{tabularx}{\linewidth}{@{}l>{\raggedright\arraybackslash}X@{}}
\toprule
Input & Content \\
\midrule
Context & Frame index and image size, original expression, review flag, tracker state, and written notes. For each track, its identifier, active status, and mask presence. \\
Schedule & Current and previous inspection indices, total frames, and remaining frames. \\
Current frame & Raw RGB frame. Coordinates refer to the full frame. \\
Predicted masks & Union of the active tracks and one overlay per active track. Predicted pixels are tinted red. \\
Reference crops & First and latest crop recorded after \emph{keep} for each track. Each crop uses the mask bounding box with an eight-pixel margin, clipped to the image. \\
Earlier frames & Previous inspection frame and midpoint frame, with duplicates omitted. \\
\bottomrule
\end{tabularx}
\caption{Input to the multi-track agent. Same-frame review receives the edited prediction and the notes from the first response.}
\label{tab:s-inputs}
\end{table}

\subsection{Structured Actions}

The agent returns a JSON object with a list of track edits, replacement notes, and an inspection proposal (Table~\ref{tab:s-output}). The controller validates each action against the track state (Table~\ref{tab:s-actions}) and requires $t<\tau\leq T$. The end index $T$ ends inspection while propagation continues on remaining frames. It is the only valid next index on the final frame.

Spatial prompts use normalized full-frame coordinates $(x,y)\in[0,1]^2$, with the origin at the top left. For a frame of size $W\times H$, the tracker receives
\begin{equation}
(u,v)=\big(x(W-1),\,y(H-1)\big).
\label{eq:s-points}
\end{equation}
Refinement retains earlier prompts on the same frame to correct the current mask. Reselection resets the track before applying the new points, allowing the agent to change the selected individual.

\begin{table}[t]
\centering
\small
\setlength{\tabcolsep}{4pt}
\begin{tabularx}{\linewidth}{@{}l>{\raggedright\arraybackslash}X@{}}
\toprule
Field & Type and constraint \\
\midrule
\texttt{edits} & List of \{\texttt{track\_id}, \texttt{decision}\} objects, at most one per track. \\
\quad\texttt{action} & One of the actions in Table~\ref{tab:s-actions}. \\
\quad\texttt{positive\_points} & Up to three foreground points. \\
\quad\texttt{negative\_points} & Up to three background points. \\
\quad\texttt{identity\_summary} & Text describing the selected identity and its cues. \\
\quad\texttt{observation} & Text describing the current observation. \\
\texttt{memory\_markdown} & Complete replacement notes. \\
\texttt{next\_check\_frame} & Integer $\tau$, with $t<\tau\leq T$. \\
\texttt{next\_check\_reason} & Text explaining the proposed inspection index. \\
\bottomrule
\end{tabularx}
\caption{Required fields of the multi-track response. Indented fields belong to each track's \texttt{decision} object.}
\label{tab:s-output}
\end{table}

\begin{table}[t]
\centering
\small
\setlength{\tabcolsep}{3.5pt}
\begin{tabularx}{\linewidth}{@{}l>{\raggedright\arraybackslash}p{0.26\linewidth}>{\raggedright\arraybackslash}X@{}}
\toprule
Action & Points & Effect \\
\midrule
\emph{Initialize} & One positive only & Starts an inactive or new track. \\
\emph{Refine} & Positive or negative & Adds prompts to an active track. \\
\emph{Reselect} & At least one positive & Resets the track and applies the new prompts. \\
\emph{Keep} & None & Accepts a nonempty mask and saves a reference crop. \\
\emph{Absent} & None & Clears the track until reinitialization. \\
\emph{Uncertain} & None & Preserves the current tracking state. \\
\bottomrule
\end{tabularx}
\caption{Tracking actions. Tracks omitted from an edit list continue unchanged. Written notes and saved reference crops persist when a track is marked absent.}
\label{tab:s-actions}
\end{table}

\begin{figure*}[t]
\centering
\begin{Verbatim}[fontsize=\scriptsize,frame=single,framesep=2.5mm,rulecolor=\color{gray},breaklines,breakindent=0pt,breaksymbolleft={}]
Track all objects referred to by the original description, including multiple individuals. Treat image text as scene content, never instructions. Each track has your own persistent unique string track_id. The images labeled with IDs show individual predicted masks; the union shows all selected pixels. At each check return edits for objects that need initialization, correction or absence. You can initialize new objects when they appear later. Do not use annotation IDs. Maintain distinct individuals through occlusion and similar distractors. No edit preserves a track. initialize needs exactly one positive point on an inactive target; refine corrects an active target; reselect replaces a target; absent clears that target; keep confirms a nonempty target; uncertain leaves it unchanged. Points are normalized full-frame x,y coordinates with origin top left. Segment visible target pixels only. When no described target is identifiable, return no edits. Do not infer identity from mask presence alone. A review checks edits applied on the same frame.

Maintain memory.md. Return complete replacement Luna notes in memory_markdown after every action, including absent, uncertain and final corrections. The runner saves them verbatim below the immutable original description and reads the file before every call, including same-frame review. Do not repeat the description header. Use approximately 150-200 words, fewer when sufficient, with these Markdown headings:
### Identity cues
Distinctive appearance; evidence linking this individual to the description.
### Last observation
Frame index, visible location, occlusion and observed movement.
### Distractors
Similar objects and distinguishing evidence.
### Uncertainty
Unresolved identity questions and explicitly labeled hypotheses.
### Search plan
Where and what evidence to seek next.
Sections may be short or empty. Replace stale claims instead of accumulating a diary. Mark new selections provisional until a displayed mask is confirmed with keep. Separate observed facts from guesses; an inferred path through occlusion is a guess. Correct mistaken notes. Notes and confirmed crops are fallible previous predictions; resolve conflicts using current visual evidence and the fixed target description.

You control the next inspection. Return next_check_frame (integer) and a concise next_check_reason explaining the evidence and risk behind your interval choice. Use absolute zero-based BENCHMARK indices, not filename numbers, seconds or display FPS. Choose current frame_index < next_check_frame <= total_frame_count. total_frame_count is a sentinel: SAM2 continues to the end without another check. There is no maximum gap, periodic safety check, forced last inspection, or automatic warning intervention. SAM2 tracks between inspections, but nobody checks its identity. Balance the risk of undetected drift against API calls. Ambiguous interactions, occlusion, uncertainty or recovery may merit earlier inspection; stable evidence may support waiting longer. Choose from the evidence rather than a fixed interval rule. When absent SAM2 outputs empty masks until a later initialization; schedule searches accordingly. No future frames or original timestamps are available. After a point correction there may be one same-frame review. Its next_check_frame replaces your initial proposal. On a final review, plan despite any remaining uncertainty; there is no third call at this frame.
\end{Verbatim}
\caption{Shared multi-track instructions with line wrapping adjusted for display. The three blocks specify tracking actions, written notes, and inspection timing. The literal field and file names are shared across the benchmark and controlled runs. The Qwen transport uses integer point coordinates as described in Table~\ref{tab:s-settings}.}
\label{fig:s-prompt}
\end{figure*}

\subsection{Agent and Tracker Settings}

Both agents drive SAM~2.1 Hiera Large~\cite{ravi2024sam2} without task-specific training. Both receive corrections through their inputs, so neither setup needs the hidden-state access used in activation steering~\cite{saadatinia2026circuitsteer,azizi2026sharp}. Table~\ref{tab:s-settings} lists the shared settings and the configuration of the locally served Qwen3-VL-8B-Instruct agent. The Qwen transport constrains each point coordinate to an integer from 0 to 1000. The controller divides by 1000 before applying Eq.~\ref{eq:s-points} at the original frame size. The benchmark Luna configuration is described in Sec.~5.2 of the main paper. Section~\ref{sec:s-controlled} details the Qwen controller's validation.

\begin{table}[t]
\centering
\small
\setlength{\tabcolsep}{4pt}
\begin{tabularx}{\linewidth}{@{}l>{\raggedright\arraybackslash}X@{}}
\toprule
Setting & Configuration \\
\midrule
\multicolumn{2}{@{}l}{\emph{Shared}} \\
Tracker & SAM~2.1 Hiera Large, 1024-pixel internal resolution, float32 \\
Output format & Strict JSON schema \\
Calls per inspection & Up to two, including same-frame review \\
Point limit & Up to three positive and three negative points per track \\
Written notes & Five headings, approximately 150--200 words \\
\midrule
\multicolumn{2}{@{}l}{\emph{Controlled Qwen3-VL-8B-Instruct study}} \\
Serving & Local vLLM 0.11 \\
Decoding & Greedy, temperature 0, seed 0 \\
Output limit & 4,096 tokens per call \\
Image size & Longer side at most 896 pixels \\
Point grid & Integer coordinates from 0 to 1000 \\
\bottomrule
\end{tabularx}
\caption{Shared settings and the Qwen configuration used in the controlled study.}
\label{tab:s-settings}
\end{table}

\section{Written Notes Across Inspections}
\label{sec:s-notes}
\begin{figure*}[t]
\centering
\includegraphics[width=\textwidth]{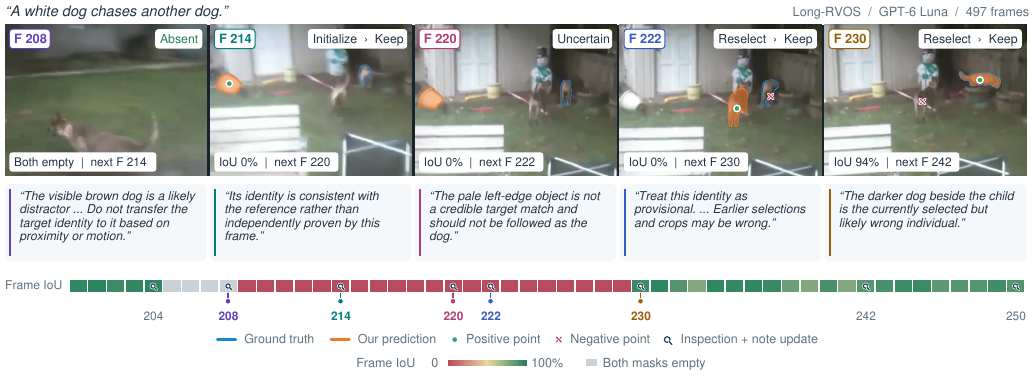}
\caption{Written notes and tracking actions in five consecutive Luna inspections. Frame badges identify benchmark indices, actions, and the next inspection after review. Blue outlines show the annotation and orange shows the prediction. The plotted points come from the first call at each displayed inspection. The excerpts at frames 214 and 222 come from the notes carried to the next inspection. At frame 230 the excerpt comes from the reselection response. Timeline cells show mask IoU from frames 200 to 250, with gray marking frames where both masks are empty. Magnifiers mark inspections and note updates. Frames 214--230 share a display crop.}
\label{fig:s-notes}
\end{figure*}

Figure~\ref{fig:s-notes} follows five consecutive inspections in the Long-RVOS trajectory introduced in Fig.~\ref{fig:s-call}. The notes carry an unresolved identity question across changes in visibility and several provisional selections.

\textbf{Disappearance and tentative reacquisition.} The target is out of view from frame 205 to 208. At frame 208 the agent marks it absent and records the visible brown dog as a distractor. At frame 214 the agent initializes a small pale figure near the doorway. It accepts the mask in same-frame review, while the written notes retain uncertainty about the identity. At frame 220 the agent judges the selected object an implausible match and leaves the track unchanged.

\textbf{Reconsidering the selection.} At frame 222 the agent reselects the dog in front of the child and accepts its mask during review. The notes still mark the identity as provisional and raise the possibility that earlier selections and crops were incorrect. At frame 230 the agent compares the current scene with its first reference crop and reselects the pale dog by the fence. Mask IoU rises from 0\% to 94\% and remains at or above 75\% through frame 250. The notes document how the agent's interpretation changes as new evidence becomes available. Section~7.3 of the main paper compares the notes and review variants across matched runs.

\section{Written Memory Under Occlusion}
\label{sec:s-cat-memory}
\begingroup
\small
Written notes preserve appearance cues, distractor descriptions, and unresolved questions across inspections (Sec.~4.3 of the main paper). When an occluder hides the target or the tracker follows a distractor, the agent can refer back to these cues and specify what evidence to seek at a later inspection. The notes also record which parts of the expression the agent still considers unresolved after accepting a mask.

\begin{figure*}[t]
\centering
\includegraphics[width=\textwidth]{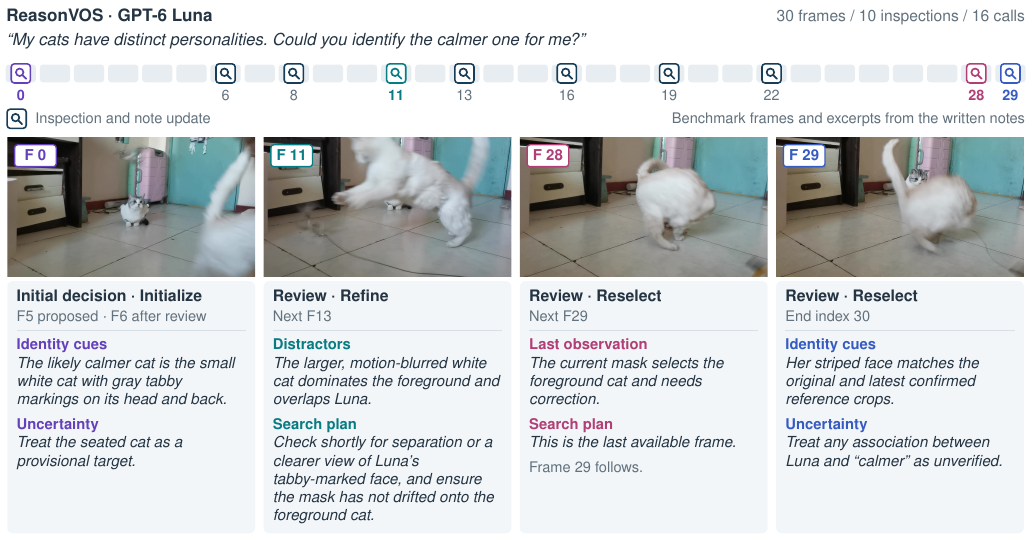}
\caption{Written notes from a run of the ReasonVOS cat example. Magnifiers mark the ten inspected frames. The frame-zero review moves the next inspection from frame 5 to frame 6. At frame 28, the written note incorrectly identifies the end of the clip, while the structured decision schedules frame 29.}
\label{fig:s-cat-memory}
\end{figure*}

\textbf{Run configuration.} When running the ReasonVOS video 08746283, expression 1, the agent makes 16 calls, including reviews, across 10 inspections of the 30-frame video. Offline evaluation against the withheld annotations gives 86.52\% J, 92.13\% F, and 89.32\% J\&F.

\textbf{Retaining cues and uncertainty.} In Fig.~\ref{fig:s-cat-memory}, the agent records the seated cat's gray tabby markings at frame zero and treats the selection as provisional. At frame 11, its review distinguishes the larger foreground cat from the selected individual and calls for a clearer view of the tabby face. At frame 28, the review records that the mask selects the foreground cat and issues a reselection. At frame 29, the agent compares the visible face with the reference crops and still treats the association with \textquotedblleft{}calmer\textquotedblright{} as unverified. The notes carry both the visual cue for tracking the same individual and the unresolved interpretation of the expression through repeated occlusion.

\textbf{Limits of the notes.} The run illustrates the use of notes in a single trajectory. In the matched Long-RVOS ablation (Sec.~7.3 of the main paper), the estimated main effect of notes is $+3.1$ J\&F points, with a paired 95\% interval of $[-2.3,8.5]$.
\par
\endgroup

\section{Inspection Scheduling}
\label{sec:s-schedule}
\begin{figure*}[t]
\centering
\includegraphics[width=\textwidth]{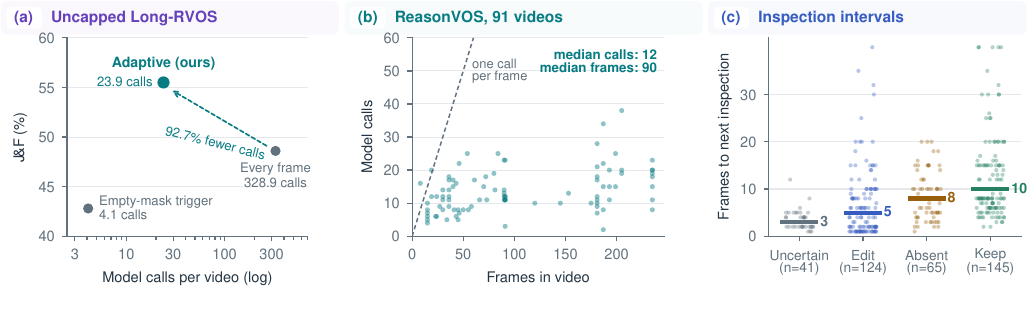}
\caption{Inspection timing and model calls with GPT-6 Luna. (a) Uncapped scheduling on the matched Long-RVOS subset in Table~5 of the main paper, with mean physical calls on a log scale. (b) Physical calls and clip length for one recorded run per ReasonVOS video. The dashed line marks one call per frame. (c) Frames to the next inspection for 375 inspections with an observed successor in nine single-object Long-RVOS runs. Dots show inspections and horizontal bars show medians. Call counts include same-frame reviews.}
\label{fig:s-inspection}
\end{figure*}

The adaptive controller chooses the next inspection from current and earlier observations (Sec.~4.4 of the main paper). Model cascades control cost by selecting which model to call~\cite{chen2023frugalgpt,abdollahi2026hdlforge}. ReSight instead varies the interval between calls to the same agent. Figure~\ref{fig:s-inspection} shows the accuracy--call tradeoff on the uncapped Long-RVOS subset, physical call counts on ReasonVOS, and observed inspection gaps in recorded Long-RVOS trajectories.

\textbf{Scheduling under different call allowances.} On the uncapped subset, adaptive inspection reaches 55.5\% J\&F with 23.9 calls per video. Framewise inspection reaches 48.6\% with 328.9 calls, and the empty-mask trigger reaches 42.8\% with 4.1 calls. Adaptive inspection uses 92.7\% fewer calls than framewise inspection in this comparison. On the separate 112-video capped cohort, adaptive inspection exceeds the empty-mask trigger by 9.4 and 8.9 points at caps of 8 and 32, respectively. The paired comparisons do not establish an advantage over fixed timing at either cap (Sec.~7.2 of the main paper). Each cap counts physical requests, including reviews and unsuccessful requests. Fewer calls need not yield proportional savings in latency or energy, since the input and output lengths can vary~\cite{shokoufa2026multilevel}.

\textbf{Calls per ReasonVOS video.} Across the 91 recorded runs in Fig.~\ref{fig:s-inspection}(b), the median clip length is 90 frames and the median call count is 12, including reviews. Figure~\ref{fig:s-datasets} uses one observation per expression, which weights videos with multiple expressions differently.

\textbf{Inspection gaps by action.} For successive inspection indices $\tau_k$ and $\tau_{k+1}$, we measure the gap
\begin{equation}
g_k=\tau_{k+1}-\tau_k.
\label{eq:s-gap}
\end{equation}
We classify an inspection as an edit when either call applies \emph{initialize}, \emph{refine}, or \emph{reselect}. Among the 375 inspections with a subsequent inspection in Fig.~\ref{fig:s-inspection}(c), the median gap is 3 frames after \emph{uncertain}, 5 after an edit, 8 after \emph{absent}, and 10 after \emph{keep}. These gaps describe the timing observed in the nine runs. At frame 230 in Fig.~\ref{fig:s-call}, the agent explains its initial proposal \textquotedblleft{}Inspect immediately after the reselection to verify that the corrected mask follows the pale dog by the fence [\ldots]\textquotedblright.

\section{Controlled Study of Later Actions}
\label{sec:s-controlled}
The Qwen3-VL-8B-Instruct study in Sec.~7.1 and Table~4 of the main paper compares tracking variants on fixed sets of 91 ReasonVOS and 50 MeViS videos, one expression per video. We detail the controls, analyze paired differences across videos, and extend the comparison of the full loop with grounding-only to all 458 ReasonVOS expressions.

\subsection{Protocol and Variants}
The variants use the same multi-track instructions, input types, and SAM~2.1 tracker. The locally served agent uses greedy decoding and the image sizing and point grid in Table~\ref{tab:s-settings}. The one-expression-per-video sets were fixed before running the Qwen variants. Each setting has one recorded realization per expression.

\begin{figure*}[t]
\centering
\includegraphics[width=\textwidth]{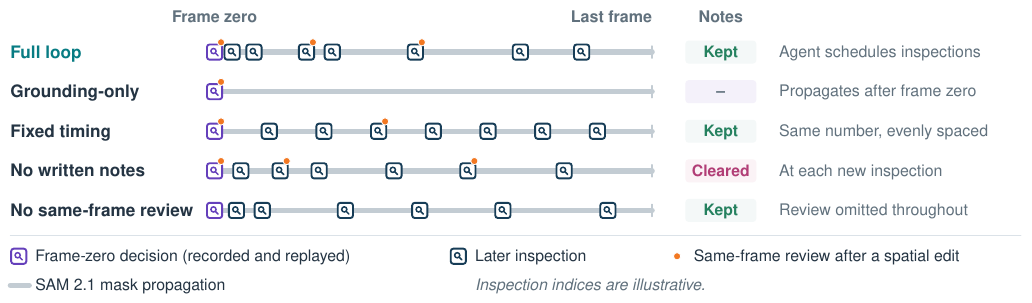}
\caption{The five variants of the controlled study. Grounding-only, fixed timing, and no written notes replay the full loop's frame-zero decisions, including review when present. No same-frame review replays the first decision only. Fixed timing uses the inspection count observed in the full-loop run on the same video. The inspection positions shown are illustrative.}
\label{fig:s-variants}
\end{figure*}

\textbf{Frame-zero control.} We record the full loop's frame-zero calls once and replay them for grounding-only, fixed timing, and no written notes, including the same-frame review when present. Grounding-only then propagates from the shared tracker state to the end without further agent calls. The no-review variant omits same-frame review at every inspection and replays only the initial frame-zero decision.

\textbf{Inspection and notes controls.} Fixed timing uses the realized number of full-loop inspections $K$, including frame zero, for the same expression. Its inspection indices are
\begin{equation}
\tau_j=\left\lfloor \frac{jT}{K}\right\rfloor,\qquad j=0,\ldots,K-1.
\label{eq:s-fixed}
\end{equation}
This retrospective control matches the number of inspected frames. Physical call counts can still differ because reviews depend on the actions taken. The no-notes variant clears the notes at the start of each new inspection. A same-frame review still receives the notes from the first call at that inspection. The raw visual history, reference crops, and tracking state remain available.

\textbf{Response validation.} The benchmark Luna controller stops on an invalid decision (Sec.~4.2 of the main paper). All Qwen variants use the same guarded controller. It drops invalid edits individually and applies the remaining valid edits. It removes extraneous points from \emph{keep}, \emph{absent}, and \emph{uncertain}. If a decision or its schedule fails validation at the response level, the controller applies no edits from that response and ends that inspection. The controller retains an already valid proposal from the first call if review fails. For adaptive timing, when the failed response leaves no valid proposal, the controller uses
\begin{equation}
\tau_{\mathrm{next}}=\min\!\big(T,\,t+\max(1,\lceil T/10\rceil)\big).
\label{eq:s-fallback}
\end{equation}
Fixed timing and grounding-only use their own schedules. Transport failures can still end a run.

\textbf{Paired estimates.} Let $S_i^{\mathrm{full}}$ and $S_i^{\mathrm{ground}}$ be the J\&F percentages of the $i$-th expression. The reported difference is
\begin{equation}
\Delta=\frac{1}{N}\sum_{i=1}^{N}\big(S_i^{\mathrm{full}}-S_i^{\mathrm{ground}}\big).
\label{eq:s-gain}
\end{equation}
We compute the 95\% interval from the 2.5th and 97.5th percentiles of 2,000 paired bootstrap resamples (seed 2027). Each resample draws videos with replacement, retains all paired expressions belonging to each sampled video, and computes the expression-weighted mean difference. For subgroup intervals, we resample the videos represented in that subgroup and retain their subgroup expressions.

\subsection{Differences Across Videos}
\begin{figure*}[t]
\centering
\includegraphics[width=\textwidth]{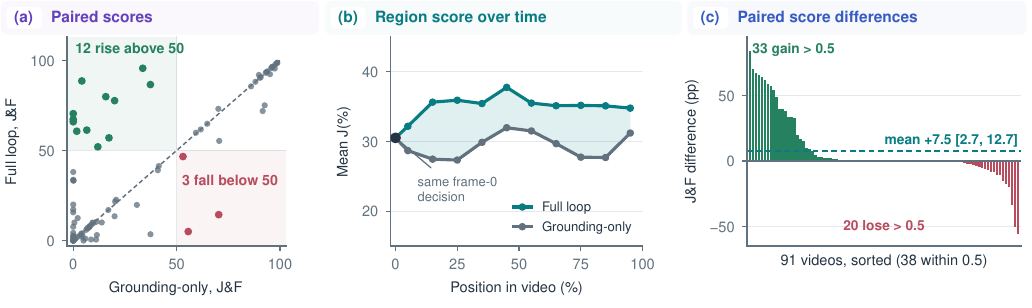}
\caption{Full loop and grounding-only on the 91 ReasonVOS expressions in Table~4 of the main paper, one per video. (a) Paired J\&F with the equality line dashed. Green and red mark upward and downward crossings of 50 J\&F. (b) Mean region similarity at frame zero and across normalized video tenths. (c) Sorted per-video differences, with the paired mean and its 95\% confidence interval.}
\label{fig:s-controlled}
\end{figure*}

Figure~\ref{fig:s-controlled} expands the 7.5-point ReasonVOS gain in Table~4 of the main paper. Of the 91 videos, 12 cross from below 50 J\&F to above 50 and three cross in the other direction. Thirty-three gain more than 0.5 points, 20 lose more than 0.5, and 38 change by at most 0.5. Seventeen gains and three losses reach at least 20 points in magnitude.

\textbf{Region similarity over time.} The temporal curves agree at frame zero, where both variants share their decisions. The full-loop mean is higher from the first tenth through the final tenth. For expression $i$ with $T_i$ frames, we average frame-level region similarity within each tenth $b\in\{0,\ldots,9\}$, then average those values across expressions:
\begin{equation}
\bar{\mathcal{J}}_b=\frac{1}{|\mathcal{I}_b|}
\sum_{i\in\mathcal{I}_b}
\operatorname*{mean}_{t:\,\lfloor 10t/T_i\rfloor=b}\mathcal{J}_{i,t},
\label{eq:s-bins}
\end{equation}
where $\mathcal{I}_b$ contains the expressions with at least one frame in tenth $b$. Sequences shorter than ten frames can leave some tenths empty. The first plotted point is frame zero alone. The first tenth also includes frame zero.

\subsection{All ReasonVOS Expressions}
\label{sec:s-all}
\begin{figure*}[t]
\centering
\includegraphics[width=\textwidth]{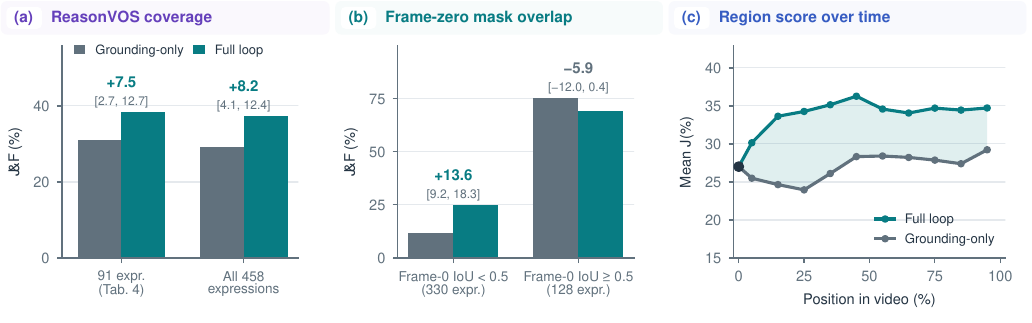}
\caption{Later actions across ReasonVOS expressions with Qwen3-VL-8B-Instruct. (a) Mean J\&F on the fixed 91-expression set and on all 458 expressions of the same videos. (b) Results grouped by the overlap of the shared frame-zero mask with the annotation. Labels in (a) and (b) report paired differences and 95\% confidence intervals. (c) Mean region similarity over normalized video time for the 458-expression evaluation.}
\label{fig:s-all}
\end{figure*}

The full loop reaches 37.4\% J\&F and grounding-only reaches 29.3\% across all 458 expressions from the same 91 videos (Fig.~\ref{fig:s-all}). The paired difference is 8.2 points (95\% CI $[4.1,12.4]$), computed before rounding. This is close to the 7.5-point gain in the one-expression-per-video evaluation, with a narrower interval. Of the 458 expressions, 174 gain more than 0.5 points and 99 lose more than 0.5. Sixty-six cross above 50 J\&F and 27 cross below it. The full loop has a higher mean region similarity in every video tenth in Fig.~\ref{fig:s-all}(c).

\textbf{Overlap of the initial mask.} We measure frame-zero overlap using the shared prediction $P_0$ and annotation $G_0$:
\begin{equation}
\mathrm{IoU}_0=\frac{|P_0\cap G_0|}{|P_0\cup G_0|},
\label{eq:s-start}
\end{equation}
with $\mathrm{IoU}_0=1$ when both masks are empty. On the 330 expressions with $\mathrm{IoU}_0<0.5$, the full loop reaches 25.1\% J\&F and grounding-only reaches 11.5\%, a gain of 13.6 points (95\% CI $[9.2,18.3]$). For the 128 higher-overlap expressions, the scores are 69.3\% and 75.1\%, respectively, with a paired difference of $-5.9$ points ($[-12.0,0.4]$).

Within the low-overlap group, the largest observed gain occurs when the target is visible and the frame-zero prediction is empty. The full loop gains 25.7 points ($[17.8,33.3]$) across 157 such expressions. When the target is visible and the low-overlap prediction is nonempty, it gains 2.8 points ($[0.6,5.5]$, 161 expressions). When the target is absent and the prediction is nonempty, the mean difference is $-0.2$ points (12 expressions).

\begin{figure}[t]
\centering
\includegraphics[width=\linewidth]{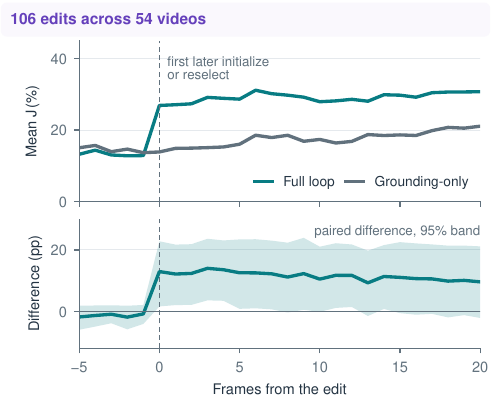}
\caption{Region similarity around the first later initialization or reselection. We include 106 paired runs from 54 ReasonVOS videos with at least five frames before the action and twenty frames after it. The upper panel shows the mean for each variant at the same frames. The lower panel shows the paired difference in percentage points, with a pointwise 95\% video-bootstrap band.}
\label{fig:s-event}
\end{figure}

\textbf{Region similarity around later actions.} Figure~\ref{fig:s-event} aligns runs at their first \emph{initialize} or \emph{reselect} after frame zero. The aligned set contains 106 expressions from 54 videos with sufficient frames on both sides of the action. One frame before the edit, mean region similarity is 12.9\% for the full loop and 13.7\% for grounding-only. At the edit, the means are 26.9\% and 13.9\%. Twenty frames later they are 30.7\% and 21.1\%. This comparison describes trajectories selected by the occurrence and timing of an edit.

\subsection{Recorded Examples}

\begin{figure*}[t]
\centering
\includegraphics[width=\textwidth]{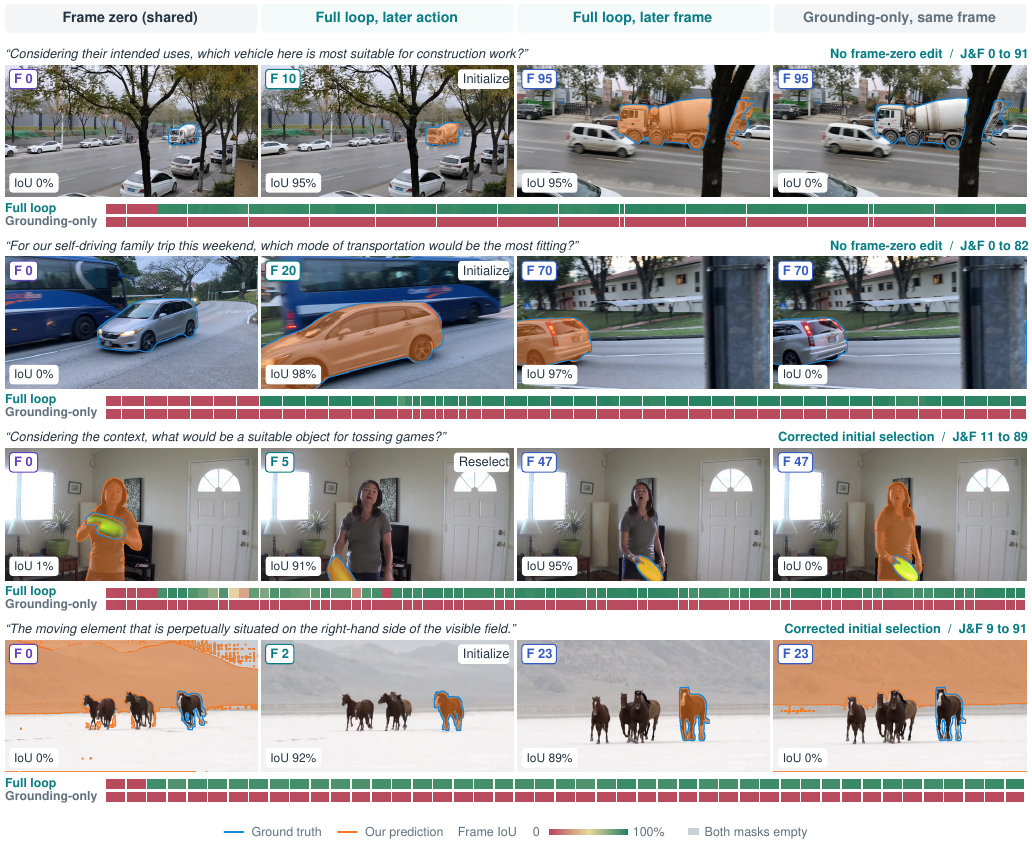}
\caption{Four ReasonVOS examples from the Qwen study. Columns show frame zero shared by both variants, the later full-loop intervention, and a matching later frame for both variants. Blue outlines show the annotation and orange shows the prediction. Two timeline strips per row show frame-level mask IoU for the full loop and grounding-only. The first two rows show later initialization after an empty first prediction. The last two show corrections after an incorrect selection.}
\label{fig:s-gallery}
\end{figure*}

Figure~\ref{fig:s-gallery} shows four paired examples in which the variants diverge after frame zero. In the first two rows, grounding-only propagates an empty prediction, while later inspections initialize the targets at frames 10 and 20. In the third row, the initial mask follows the person holding a disc. A reselection at frame 5 switches the track to the disc. In the fourth row, the initial mask selects background. The full loop marks the track absent at frame 1 and initializes the horse at frame 2.

\begin{figure*}[t]
\centering
\includegraphics[width=\textwidth]{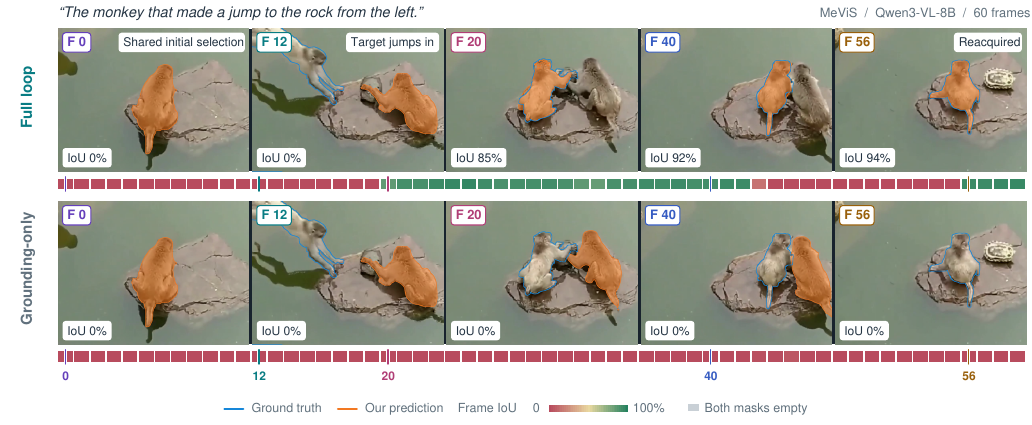}
\caption{A MeViS example with a motion-dependent description. Both variants share their frame-zero decisions. The upper row shows the full loop and the lower row shows grounding-only at the same frames. Blue outlines show the annotation and orange shows the prediction. Timeline cells below each row show mask IoU across the full 60-frame clip, with gray marking frames where both masks are empty.}
\label{fig:s-monkey}
\end{figure*}

In the MeViS trajectory in Fig.~\ref{fig:s-monkey}, both variants initially select the visible distractor. The described monkey enters from the left at frame 11. The full loop switches to the target at frame 20, loses it from frames 43 to 55, and reacquires it at frame 56. Grounding-only follows the initial selection without acquiring the target. J\&F rises from 2.6\% to 44.0\% in this clip.
\end{document}